\documentclass[10pt,twocolumn]{article}
\usepackage[T1]{fontenc}
\usepackage{times,microtype}
\usepackage[letterpaper,margin=0.72in,top=0.72in,bottom=0.78in]{geometry}
\usepackage{amsmath,amssymb,mathtools}
\usepackage{graphicx,booktabs,tabularx,array,multirow}
\graphicspath{{figures/}}
\usepackage{enumitem,caption,float,balance,placeins}
\usepackage[numbers,sort&compress]{natbib}
\usepackage[colorlinks=true,allcolors=blue]{hyperref}
\hypersetup{pdftitle={Diagnosing State Validity in Agent-Generated Code}}
\usepackage{xcolor}
\setlist[itemize]{leftmargin=1.25em,itemsep=1pt,topsep=2pt}
\setlist[enumerate]{leftmargin=1.5em,itemsep=1pt,topsep=2pt}
\newcommand{\code}[1]{\texttt{#1}}
\newcommand{\task}[1]{\textit{#1}}
\newcommand{\term}[1]{\textbf{#1}}

\usepackage{framed}
\newif\ifanon
\IfFileExists{anon.flag}{\anontrue}{\anonfalse}
\title{\vspace{-1.0em}\LARGE\bfseries Diagnosing State Validity in Agent-Generated Code}
\ifanon
\author{Anonymous submission}
\else
\author{\large Abhishek Kaushik, \quad Jordan Feldstein, \quad Dalila P\^irvu\thanks{Corresponding author: \href{mailto:dalila.pirvu@invisible.email}{\texttt{dalila.pirvu@invisible.email}}.}, \quad Krishnendu Ray, \quad Leo Tsourides\\[0.5em]
\normalsize\itshape Invisible Technologies Inc.}
\fi
\date{}

\begin{document}
\maketitle
\vspace{-1.3em}

\begin{abstract}
In exact search and optimization, programs must decide which partial solutions to represent, update, and retain. An incorrect decision can remove information needed to reach the optimum, even when the program passes every hidden test. We examine fifteen programs written by coding agents for seven exact optimization tasks. Each passed every hidden test and received full verifier reward, yet each is incorrect on a valid input.

We establish each error independently of the task's reference solution, using a proof, an exhaustive oracle, or a permitted plan checked by a simulator derived from the task statement. We then investigate whether the error arises from how the program represents, updates, or retains its working state. Eight programs show evidence of a specific state defect: in six, changing the implicated retention or transition decision restores an independently established comparison value on the input that exposed the error; in two, we exhibit merged or omitted histories without a restoring edit. Five more return the correct answer when switched from an approximate fallback to their own exact branch, without locating the error within the fallback. One fails on an input that activates its fallback, with no edit tested, and one remains unlocalized. No edit establishes global correctness.

Some hidden suites never reached the decisions implicated in these failures; others reached them without exposing an incorrect answer. These cases establish concrete false-positive verifier outcomes, not their prevalence or any effect on training. These failures suggest that evaluations should test not only whether a program produces the correct output, but also whether its state representation, updates, and retention decisions preserve the information required for later decisions.
\end{abstract}

\section{Introduction}\label{sec:introduction}
Exact search and optimization algorithms reduce computation by merging partial solutions or discarding candidates that cannot improve the result. These reductions are safe only when they preserve the answer required by the task. Dynamic programming summarizes the relevant history (the sequence of choices made so far) in a state, while dominance arguments justify pruning candidates whose removal cannot worsen the optimum \citep{bellman1957dynamic,ibaraki1977power}. A program can fail when it merges histories with different possible continuations, discards a history needed later, or updates its state in a way the task rules forbid.

Executable tests are central to evaluations of generated code. Benchmarks such as HumanEval, LiveCodeBench, and SWE-bench judge a submission by running it against tests \citep{chen2021code,jain2024live,jimenez2023swe}, and on USACO a submission is accepted if it produces the expected outputs on all hidden tests under the stated time and memory limits \citep{shi2024usaco}. The same verifier can also supply the training signal in reinforcement learning with verifiable rewards (RLVR) \citep{lambert2024tulu}. In an exact optimization task, a program can pass every hidden test even if it discards a partial solution needed to reach the optimum on some other valid input, because a test examines the program's output on one input and not the decisions about what to represent, update, and retain behind it. Such a program counts as a benchmark success and would earn full reward if the verifier were used for training.

Stronger test suites and adversarial inputs have exposed errors in programs that passed their original evaluations \citep{liu2023evalplus,wang2025codecontestsplus,he2026hardtestgen,hort2025codehacks,shi2026codehacker}. Behavioral comparisons of SWE-bench patches and counterexample-generation benchmarks address related gaps between test acceptance and correctness \citep{wang2026patchdiff,sinha2025refute,deng2026beyond}. We investigate whether errors in programs that pass their hidden tests can be traced to decisions about how they represent, update, or retain their working state.

We use \emph{state validity} to describe whether that working state preserves the ability to compute the required optimum. Here, state refers to information the generated program stores and updates as it runs, such as the last two checkpoints selected or the partial solutions still under consideration. It does not refer to the language model's neural state or conversation memory. Our diagnostic criteria draw on state abstraction and equivalence: histories may be merged safely when the distinctions between them cannot affect the relevant continuations \citep{givan2003equivalence,li2006abstraction}. This is a sufficient condition for safe merging, not a requirement that every correct algorithm retain every distinguishable history. Section~\ref{sec:defs} separates representation, transition, and retention defects and states the conditions used in the diagnoses.

To illustrate the problem, we use the task \task{Twin Echo Relay}. A program receives a sequence of checkpoints, each with a reward, and chooses a subsequence of them to maximize the total reward. Whether a checkpoint may be chosen depends on the two checkpoints chosen just before it, so each partial solution carries its own history of earlier choices. One accepted program keeps only the 200 highest-scoring histories. In one of our constructed inputs (Section~\ref{sec:retention}), 201 histories compete for those places. The history with the lowest score so far is the only one eligible for a valuable final checkpoint, but the cap discards it. The program returns 1,001 rather than the proved optimum of 1,002. Removing the cap restores the optimum on this input. The program nevertheless passed all fifteen hidden tests. A test must therefore do more than reach the cap: it must make the discarded history affect the answer. We call a valid input that independently establishes an incorrect program output a \emph{witness}.

Diagnosing a failure requires more than producing a counterexample. Fault localization, delta debugging, and counterexample-guided repair investigate the inputs, program states, and decisions responsible for program errors \citep{zeller2002simplifying,zeller2002isolating,orvalho2025cegis,orvalho2026mentor}. Counterexample-guided abstraction refinement uses counterexamples to identify distinctions an abstraction needs to preserve \citep{clarke2000cegar}. We examine concrete errors in programs that passed their original verifiers and use instrumentation and targeted edits to test state-related explanations. Because reference solutions can also be incorrect, we separate correctness evidence from agreement with a reference, in the setting of the test-oracle problem \citep{weyuker1982testing,barr2015oracle}.

We study fifteen accepted programs, written by coding agents, across seven exact optimization tasks. Each is incorrect on an input meeting the study's validity criteria, which require the input to satisfy the task's stated input format and constraints and, for tasks without stated size limits, an exact computation to finish within the verifier's time limit (Section~\ref{sec:selection}). Proofs and exhaustive oracles (independent exact procedures that consider all permitted possibilities needed to determine the answer on a specified finite domain) establish correct answers on specified inputs or finite domains. Verified permitted plans provide a separate form of evidence: a plan that outperforms a program's reported value proves that output nonoptimal without necessarily determining the optimum.

We ask three questions: which state defects can be diagnosed in the accepted programs (RQ1), why the original verifiers accepted the incorrect programs (RQ2), and whether the same diagnostics expose failures in other programs from the two sources of tasks (RQ3). Sections~\ref{sec:defs} and~\ref{sec:selection} define the diagnostic categories and the evidence required to assign them. We distinguish restrictions on search, approximate fallbacks, and specific defects in how programs represent, update, or retain state. In these terms, eight programs have evidence of a specific state defect. Eleven targeted edits restore independently established comparison values on their witnesses; six of those edits localize a retention or transition defect, while five switch from a fallback to an exact branch. The other two specific diagnoses are an exhibited collision (a concrete pair of merged histories with different futures) and an omitted history (an optimal history the program cannot represent), neither with a restoring edit.

We establish incorrect outputs independently of the task reference solutions, investigate the decisions responsible for those outputs, and propose tests that could expose similar errors. Our findings concern individual programs, and the responsible state decisions are identified only where the evidence permits. Because programs were selected retrospectively and follow-up differed by route (a model configuration), the findings do not estimate prevalence or compare models. The proposed testing procedure requires prospective evaluation before its effectiveness on new programs can be assessed. Terms used in this paper are collected in Appendix~\ref{app:glossary}. The programs, witnesses, and checks behind the fifteen cases are released in a companion package\ifanon\else\footnote{\url{https://github.com/invisible-tech/state-validity}}\fi{} (Code and data availability).

\section{State validity and diagnostic evidence}\label{sec:validity}
\subsection{State-validity criteria}\label{sec:defs}
We use \term{state validity} to describe whether a program's working state preserves the ability to compute the required optimum. We examine three obligations: representing enough information, updating it according to the task rules, and retaining enough alternatives to preserve the optimum. Twin Echo illustrates the difference between safe merging and unsafe pruning. Two histories ending on the same two checkpoints have identical possible continuations and residual values, so retaining only the one with the higher accumulated score is safe. The capped program, however, discards histories because they rank outside the top 200, not because they cannot improve the optimum. A different failure occurs when a program updates its state in a way that violates the task's rules, as in the Ember and Fuse program whose update grows a required ten-module set to fifteen (Section~\ref{sec:transition}). We formalize these conditions below. We analyze resource failures separately. The criteria below help diagnose an independently established error; they do not characterize every correct algorithm.

Fix a deterministic task contract $C$ and two histories $h_1,h_2$ at the same stage of the same input. Let $\phi(h)$ be the program's representation of history $h$. Let $\Pi_C(h,a)$ equal 1 if continuation $a$ is permitted and 0 otherwise. For a permitted continuation, let $V_C(h,a)$ denote its residual value. Define future equivalence by
\begin{equation}
\begin{aligned}
 h_1 \equiv_C h_2 \iff {}& \forall a,\\
 &\Pi_C(h_1,a)=\Pi_C(h_2,a),\\
 &\Pi_C(h_1,a)=1 \Rightarrow V_C(h_1,a)=V_C(h_2,a).
\end{aligned}
\label{eq:future-equivalence}
\end{equation}
Two histories are thus equivalent when the task treats them identically from this point on, and a representation is future-sufficient when
\begin{equation}
 \phi(h_1)=\phi(h_2) \Rightarrow h_1\equiv_C h_2.
 \label{eq:sufficient}
\end{equation}
When total value is the sum of accumulated and residual value, retaining the best accumulated value for each future-equivalent state is sufficient for safe merging. Future equivalence is not necessary for every correct optimization algorithm: an exact algorithm may discard a history that is not equivalent to any retained one, provided a sound dominance argument shows it cannot improve the optimum \citep{ibaraki1977power}. Merging and capping can also be legitimate when their construction justifies a bound and the result is reported as such \citep{bergman2016decision}. We call a violation of Eq.~\eqref{eq:sufficient} a \emph{collision}: two histories mapped to the same state differ in the permissibility or residual value of at least one continuation. A collision alone need not change the optimum. An independent witness shows the program to be incorrect, and the diagnostic evidence must connect the lost distinction to that failure. The requirement that merged histories be indistinguishable by future continuations has an analogue in automata minimization \citep{nerode1958linear}.

Equation~\eqref{eq:sufficient} presupposes that the representation is defined for the histories under consideration. A program can also fail through incomplete \emph{representation coverage}: its representable histories exclude every optimal solution. An exhibited optimal history with no corresponding program state is evidence of such a failure only when no representable alternative attains the optimum. We call this an \emph{omitted history}. An omitted history does not violate Eq.~\eqref{eq:sufficient}, which compares two represented histories: an undefined state does not falsify an implication between defined ones.

The remaining diagnostics concern updates and pruning. A \term{transition defect} either admits an update that violates the task rules or computes the incorrect represented successor for a permitted event. Let $T$ be the program's state-update rule and $h\cdot e$ the history obtained by appending event $e$ to $h$. The latter defect occurs when
\begin{equation}
 T(\phi(h),e)\neq\phi(h\cdot e)\quad\text{for some permitted event } e.
 \label{eq:transition}
\end{equation}
A \term{pruning defect} worsens the best value attainable from the retained frontier. Let $F$ be a frontier, $P$ a pruning operator, and $\sigma$ the remaining input. Let $B_C(F,\sigma)$ be the best total value attainable from $F$, including the accumulated value of each history. For a maximization task, a pruning defect is exhibited when
\begin{equation}
 B_C(P(F),\sigma) < B_C(F,\sigma).
 \label{eq:pruning}
\end{equation}
For a minimization task, reverse the inequality. Equation~\eqref{eq:pruning} tests whether pruning worsens the best attainable value on the specified continuation; it does not require the histories to be future-equivalent.

\subsection{Reference-independent evidence of incorrectness}\label{sec:proving}
We establish incorrectness in three ways. A proof or an exhaustive oracle fixes the correct answer on the tested input. A verified permitted plan can show that the reported value is not optimal without determining the optimum; we use it when the reference solution is not independently certified. A plan constructor (box below) supplies a concrete plan, and a separate simulator, written from the task statement, checks that the plan is permitted and recomputes its value.

\begin{center}
\fbox{\begin{minipage}{0.96\columnwidth}\footnotesize
\textbf{Method: construct a permitted plan and check it with a simulator written from the task statement.}
\emph{Applies when} a task's reference is a relaxation or is otherwise unproved, and the task's answer is the value of a plan.
\emph{Constructor:} a beam search over exact configurations of the game that applies only permitted moves and returns the value of one concrete plan, with its move sequence.
\emph{Simulator:} a second program written from the task statement alone (operations, conditions on permitted moves, end constraint) that replays the move sequence and rescores it.
\emph{Verdict:} a verified permitted plan that outperforms the program's answer proves that answer nonoptimal. A plan that matches the reference value shows that this value is attainable; it shows optimality only if an independent bound excludes a better value. A plan that outperforms the reference proves the reference incorrect. Failure to find a better plan is inconclusive.
\end{minipage}}
\end{center}

Appendix~\ref{app:hidden} reports the plans used to check program outputs and a separate comparison of the constructor with the references.

\subsection{What a state diagnosis establishes}\label{sec:interface}
We treat incorrectness and diagnosis as separate claims: a witness establishes an incorrect output, and a diagnosis connects that failure to a decision about the program's working state, using instrumentation or a targeted intervention where available. Section~\ref{sec:selection} defines the mechanism and intervention labels used in the results.

A witness constructed after inspecting a program can establish its error and help diagnose its cause. Applied unchanged to a previously uninspected program, it can also provide evidence that the failure recurs. We distinguish program-derived witnesses from the program-independent random testing that found one Survey Line program, \code{ZuFaWR3} (Section~\ref{sec:zufa}). Prospective evaluation would fix the tasks and checks before generating new programs (Section~\ref{sec:prospective}).

\section{Study design}\label{sec:design}
We use dynamic-programming tasks because they make visible the information a program retains, the transitions it applies, and the alternatives it discards. Their outputs can often be checked by proof or exhaustive enumeration, and targeted edits can test a suspected cause. Our boundary experiments vary frontier width, the number of partial solutions competing at a critical step, without independently varying task horizon (the number of dependent steps). Twin Echo uses at most three accepted checkpoints, while Genetic Research uses trees of depth two. We therefore test the effect of increasing the number of competing histories, not the effect of increasing the number of dependent steps. Studying the latter would require varying task horizon at fixed frontier width.

\subsection{Study populations and their roles}\label{sec:populations}
The study uses several overlapping populations, each supporting a different part of the analysis (Table~\ref{tab:populations}). The fifteen confirmed incorrect programs come from seven tasks (Section~\ref{sec:tasks}), while a separate uniform testing protocol examines 92 recoverable programs on the eight diagnostic tasks. These populations serve different purposes and do not provide a common denominator for estimating failure rates. Smaller subsets are introduced where they are used and listed in Appendix~\ref{app:denominators}.

\begin{table}[t]
\centering\footnotesize
\setlength{\tabcolsep}{3pt}
\begin{tabularx}{\columnwidth}{@{}>{\raggedright\arraybackslash}p{0.8in}>{\raggedright\arraybackslash}X>{\raggedright\arraybackslash}p{1.05in}@{}}
\toprule
\textbf{Population} & \textbf{Size} & \textbf{Supports}\\\midrule
Programs with confirmed errors & 15 programs on 7 tasks (6 distinct games; 4 archive tasks, 3 diagnostic tasks) & falsification, mechanism, and intervention evidence (RQ1)\\
Programs on the eight diagnostic tasks & 92 programs, 52 of them accepted, on 8 tasks (6 distinct games) & the uniform retrospective protocol (RQ2)\\
Audited tasks & 13: the 8 diagnostic tasks and 5 archive tasks & hidden-suite replay; reference and statement audit (RQ2)\\
The 67-task archive & 804 runs, 378 of them accepted & provenance, judge grades, other failures, the lexical screen (RQ2, RQ3)\\
\bottomrule
\end{tabularx}
\caption{The four main study populations and what each supports. A game is the underlying rule system of a task, and several tasks can be presentations of one game (Section~\ref{sec:tasks}). A replay is our rerun of a program on its hidden tests; the original verdict is the verifier's verdict at the time of the agent run. The six confirmed programs on the diagnostic tasks are among the 52 accepted programs there.}
\label{tab:populations}
\end{table}

The programs came from two sources of dynamic-programming tasks. The \emph{67-task archive} is outcome-selected: it keeps the tasks on which at least one route produced an accepted program (Appendix~\ref{app:denominators}). A \emph{route} is a model configuration, including its wrapper. We refer to the four archived configurations as Opus, Gemini, Sol, and Fable (identifiers in Appendix~\ref{app:routes}). The archive contains 804 runs in an initial grid of three runs per route and task across the four routes; program source was reconstructed from the agent transcripts for 794 runs (Appendix~\ref{app:time}). We tested accepted programs with a lexical screen, a search of each program's source text for visible caps, cutoffs, and budgets (a program it matches is called flagged), and with selected targeted checks (Section~\ref{sec:recurrence}, Appendix~\ref{app:routes}).

The eight diagnostic tasks were created after the archive runs and are not drawn from it (Task provenance). We applied the same inclusion criteria to programs from both sources, using the feasibility rule in Section~\ref{sec:selection} when a task omitted size limits.

The fifteen programs come from seven tasks, all exact optimization problems in the style of programming contests. In \task{Twin Echo Relay}, the solver selects checkpoints on alternating sides; from the third selection onward, eligibility depends on the previous two selections. \task{Genetic Research Trait Selection} (\task{Genetic Research} below): choose nonadjacent vertices of a tree, scoring their values plus a bonus per distinct trait. \task{The Mysterious Land}: cut an array into blocks of prescribed lengths, in an order of the solver's choosing, to maximize the blocks' values. \task{Swap Values On Tree}: after at most $K$ value swaps, maximize the vertex sum along a path. \task{Ember and Fuse}: choose exactly $S$ modules to pre-ignite, to maximize a simulated score. \task{Twin Archive Audit} and \task{Survey Line Reconstruction} are two presentations of one two-row game (Section~\ref{sec:tasks}).

By task, the fifteen are \task{Ember and Fuse} (five programs), \task{Survey Line Reconstruction} (three), \task{Twin Echo Relay} and \task{The Mysterious Land} (two each), and \task{Genetic Research}, \task{Swap Values On Tree}, and \task{Twin Archive Audit} (one each); four tasks are archive tasks and three are diagnostic tasks. We describe the eight diagnostic tasks next.

\subsection{The eight diagnostic tasks and their references}\label{sec:tasks}
For the eight diagnostic tasks, we hold a task statement, a reference solution with its validation results, a description of the intended working state (the state specification), the seeded inputs, and the witness inputs used to evaluate candidate programs. The seeded inputs are 40--60 small random instances per task, generated from a fixed seed without reference to any program. The \emph{state specification}, derived from the reference solution, records its representation $\phi$, intended transitions, compression rules and stated justifications, and candidate insufficient abstractions (Appendix~\ref{app:certs}). It describes the reference solution; it does not prove the reference correct. Reference validation records agreement with an independent small-domain oracle and runtime on evaluated inputs at the stated maximum. We call these two checks the \emph{reference-quality gate}; passing them is not a proof of correctness over the full input domain.

The eight state specifications describe six distinct forms of working state, which we call \emph{state kinds}. Each kind names information in the proposed state $\phi$ that may matter for later decisions: a program may encode it differently or omit it when a sound argument preserves the optimum (Section~\ref{sec:defs}). A new task is classified by reading its state specification the same way. Appendix~\ref{app:certs} defines these descriptive categories alongside the reference states.

\task{Twin Archive Audit}, \task{Survey Line Reconstruction}, and \task{Paired Belt Scoring} are presentations of the same game. At each turn, before the current column is scored, the player may do nothing or choose one row, swap two adjacent entries in that row, and erase exactly one of them.

Paired Belt is the game as written: erased entries become 0, and the score is maximized. Twin Archive is its penalty complement $c\mapsto D-c$, where $D$ is the maximum penalty: erased entries become $D$, and the penalty is minimized. Survey Line is the game on interval lengths with time reversed. Run backwards, an operation that reconstructs a collapsed interval is a swap that erases one of the two entries, and the free starting arrangement becomes the reversed game's final state (Appendix~\ref{app:hidden}). The three references use a source-trace relaxation. The reference's state keeps, per row, the last original source used and whether it is still active. The relaxation is not proved tight: it has not been shown that a permitted plan attains every value the relaxation returns. With these reductions, the eight diagnostic tasks comprise six distinct games.

A program is \emph{falsified} when a valid witness shows it to be incorrect, and ``not falsified'' when no completed check finds a disagreement (an operational label, defined with the protocol in Section~\ref{sec:protocol}). The reliability of a ``not falsified'' result depends in part on the reference used to check it. Table~\ref{tab:tasks} reports the checks performed on each reference and the limitations found. For two references the independent oracle is a brute force oracle that we wrote from the statement during the audit (Deferred Clearance 2,000 of 2,000 random instances at $N\le12$; Resonant Core 2,000 of 2,000 at $N\le16$). Two diagnostic tasks, Twin Echo and Twin Maturity, fail the gate (Table~\ref{tab:tasks}; Section~\ref{sec:verifiers}).

Each of the eight has an exhaustive oracle at small sizes, and the Twin Archive oracle also checks the other two presentations of the shared game through the reduction. The five audited archive tasks (Genetic Research, Swap Values On Tree, Ember and Fuse, The Mysterious Land, and School Manager, which is supplementary) have witnesses and oracles but no state specification, so the protocol does not score them.

\begin{table*}[t]
\centering\footnotesize
\setlength{\tabcolsep}{3pt}
\begin{tabularx}{\textwidth}{@{}>{\raggedright\arraybackslash}p{1.15in}>{\raggedright\arraybackslash}p{1.45in}>{\raggedright\arraybackslash}X>{\raggedright\arraybackslash}p{0.98in}@{}}
\toprule
\textbf{Task (game no.)} & \textbf{Reference working state} & \textbf{Reference status and quality gate; key evidence} & \textbf{Falsified / accepted}\\\midrule
Twin Echo Relay (1) & last two accepted checkpoints $(h,j)$ & \emph{intended exact method; fails the gate (limit).} Oracle 40/40; fails on 6 of 24 large two-sided inputs (120\,s cap) & 2 / 4\\
Twin Archive Audit (2) & per-bank source and active flag, operation budget & \emph{unproved relaxation; passes.} Oracle 60/60 at $n\le6$; constructor proves 54/54 reported random-testing disagreements & 1 / 6\\
Survey Line Reconstruction (2) & reversed turn, used budget, per-line source and active flag & \emph{unproved relaxation; passes.} Seeded oracle check 60/60; constructor proves 102/102 reported random-testing disagreements & 3 / 7\\
Paired Belt Scoring (2) & per-belt source and active flag, budget & \emph{unproved relaxation; passes.} Oracle 60/60 & 0 / 3\\
Twin Maturity (3) & critical point, clearance, active upgrade & \emph{intended exact method; fails the gate (reference).} Oracle 60/60; aborts on 129 of 279 inputs; value bound conflicts with the format & 0 / 8\\
Deferred Clearance (4) & checkpoint, selected training subset & \emph{intended exact method; passes.} Brute force 2,000/2,000 at $N\le12$; value bound conflicts with the format & 0 / 11\\
Resonant Core (5) & stable boundary, counts, and parity & \emph{intended exact method; passes.} Brute force 2,000/2,000 at $N\le16$ & 0 / 8\\
Octant Clockwork (6) & last card, next phase & \emph{intended exact method; passes.} Oracle 40/40; suite stops at $N=5\cdot10^4$ & 0 / 5\\
\bottomrule
\end{tabularx}
\caption{The eight diagnostic tasks, the strength of each reference solution, and how many accepted programs were falsified. Game numbers identify the underlying game. The working state is the one each state specification records for the reference (state kinds: Appendix~\ref{app:certs}). In the reference-evidence column, $x/y$ counts successful checks among $y$ tested instances (for the plan constructor, disagreements proved over disagreements reported). ``(limit)'' marks a reference that fails to finish within resource limits at the stated maximum, and ``(reference)'' one that is incorrect or aborts on inputs within the stated constraints. ``Exact'' describes the stated algorithmic approach, not successful implementation on every input. Detailed checks and statement limitations appear in Appendices~\ref{app:certs} and~\ref{app:audit}.}
\label{tab:tasks}
\end{table*}
\subsection{Program selection and evaluation criteria}\label{sec:selection}
Each program is identified by the seven-character label of the agent run that produced it (for example, \code{gb5QFNc}); the labels are opaque and carry no information about the model or the task. The fifteen programs were selected retrospectively rather than sampled from a predefined population, so their count cannot be used to estimate a failure rate (Table~\ref{tab:denominators}); they were found in four ways. We found eight cases by inspecting individual programs. The lexical screen led to five more: four \task{Ember and Fuse} programs failed on inputs generated beyond their own thresholds, and \code{cXtWhNz} failed on an existing witness (Section~\ref{sec:recurrence}). A fixed family of constructed Twin Echo inputs, in which the number of competing histories varies, found a second capped program that the screen had not flagged. Random testing at the stated limit exposed the remaining program, \code{ZuFaWR3} (Section~\ref{sec:zufa}). Nine of the fifteen programs came from archive tasks, which were written without instructions about state. These nine account for eight of the eleven restoring edits. The lexical screen that found five of them witness-tested 13 accepted archive programs, ten of them from one route.

A mechanistic claim also requires that we localize the program decision involved; where possible, we test a targeted intervention that changes only the implicated cap, threshold, search budget, or transition. Agreement with a reference solution or among independently generated programs can corroborate a case but does not by itself establish it. Verifier acceptance is an observed outcome, not evidence of correctness. Appendix~\ref{app:ledger} gives the evidence for every confirmed case.

All agent runs used mini-swe-agent version 2.4.6, a minimal scaffold from the SWE-agent project \citep{yang2024sweagent}, in a containerized sandbox. On the diagnostic tasks, the runs consist of an initial grid of three runs per route and task and 12 later Fable reruns that filled cells missing from the grid (Appendix~\ref{app:time}). Agents had 60 minutes on archive tasks and 45 minutes on the diagnostic tasks. The verifier allowed 30\,s per hidden test. The agent received a one-line system prompt and a user message that wrapped the task statement and its I/O contract in the scaffold's standard template, which asks for a Python solution and encourages the agent to test edge cases. The agent was not shown the hidden suite and was not told about the reward or the 30\,s per-test limit; the archive tasks' statements have no constraints section and state no input-size limits. The agent's interaction time and the program's runtime per hidden test are separate budgets. Appendix~\ref{app:time} reports the measured interaction times.

The hidden tests number 15 per audited task, except Paired Belt, which has 101.

A program is confirmed only when it is verifier-accepted and shown incorrect on a valid input independently of the reference: by a hand proof or an exhaustive oracle on a small domain, which fix the correct answer, or by a constructed permitted plan whose value, reproduced by a simulator written from the statement, beats the program's (Section~\ref{sec:proving}). ``Valid'' means satisfying the stated input format, domain, structural constraints, and size limits. For the five audited archive tasks whose prompts omit size limits, we additionally require an exact computation to finish within the 30\,s limit (the repaired program, where the reference solution does not). This is an operational standard adopted for the study; because the archive prompts state no input domain, it is not a statement of the tasks' intended domain. An exhaustive check covers only the finite domain it enumerates, which we state each time; it does not establish that the program is correct on all inputs. Mechanisms are assigned by the criteria of Section~\ref{sec:defs}. We report computational closure failures, in which the program cannot finish within the resource limit, separately as resource failures; a timeout alone establishes neither correctness nor a state defect.

For each confirmed failure, we distinguish what the evidence tells us about its cause from what a targeted edit demonstrates. A specific diagnosis identifies a retention or transition decision, a pair of merged histories with distinct futures, or an omitted history for which no representable alternative attains the optimum. A strategy switch can implicate an approximate fallback without locating its internal error. When the only evidence is that the failing input activates the fallback, we record an association. When no relevant decision is identified, the cause is reported as unlocalized.

The targeted edit tests whether the comparison value is restored on the witness. A localizing edit changes the implicated retention or transition decision. A strategy switch changes a threshold so that the program runs its own exact branch. Section~\ref{sec:rq1} and Table~\ref{tab:card} report the diagnosis and the intervention separately.

\section{RQ1: diagnosing errors in verifier-accepted programs}\label{sec:rq1}
Table~\ref{tab:card} reports the fifteen programs and the evidence for each diagnosis. Eight have evidence of a specific state defect: six have localizing edits, and two have an exhibited collision or omitted history. Five further programs have fallback-level evidence from a strategy switch, one has only an association with an activated fallback, and one remains unlocalized. The eight specific diagnoses and eleven restoring edits overlap in six programs.

The two Twin Echo programs and Genetic Research directly exhibit the frontier loss in Eq.~\eqref{eq:pruning}. For the Swap Values program and the beam-6,000 Survey Line program \code{6DNda5T}, a restoring edit supports unsafe retention, but no frontier comparison was measured; we label these two cases \emph{intervention-supported unsafe retention}. A single-decision edit tests whether changing that decision removes the observed failure. It can miss causes that require several changes together \citep{halpern2005causes}.

\begin{table*}[!t]
\centering\scriptsize
\setlength{\tabcolsep}{3pt}
\begin{tabularx}{\textwidth}{@{}>{\raggedright\arraybackslash}p{1.45in}>{\raggedright\arraybackslash}p{1.55in}>{\raggedright\arraybackslash}X>{\raggedright\arraybackslash}p{1.25in}>{\raggedright\arraybackslash}p{1.45in}@{}}
\toprule
\textbf{Program} & \textbf{Program output / independently established comparison} & \textbf{Diagnosis} & \textbf{Targeted change} & \textbf{Specificity; intervention}\\\midrule
Twin Echo Relay \code{gb5QFNc}$^\ddagger$ & 1,001 / 1,002; proof & Pruning: keeps the 200 best histories & Cap lifted (unbounded) & Specific; localizing edit \\
Twin Echo Relay \code{8QPVLV2}$^\ddagger$ & 1,001 / 1,002; proof & Pruning: keeps the 120 best histories & Cap lifted (unbounded) & Specific; localizing edit \\
Genetic Research \code{4qqE6mP} & 1,149 / 1,156; proof & Pruning: 4,096 trait masks & Cap raised (to the witness) & Specific; localizing edit \\
Swap Values On Tree \code{z2q3JRk} & 31,339 / 31,383; exhaustive oracle$^\dagger$ & Intervention-supported retention: searches 166 of 1,800 starts & Budget raised (to the witness) & Specific; localizing edit \\
Survey Line \code{6DNda5T} & 11,003,014 / 12,001,014; constructed plan, verified & Intervention-supported retention: keeps the 6,000 best states & Beam raised (to the witness) & Specific; localizing edit \\
Ember and Fuse \code{R6DG7sj} & 44,079 / 39,375; exhaustive oracle & Transition: a stale index grows a 10-module set to 15 & Guard on the transition & Specific; localizing edit (answer above the optimum) \\
\midrule
Twin Archive Audit \code{QbzoN8J} & 17 / 16; exhaustive oracle, constructed plans at $n\in[8,22]$ & Collision: parked and idle histories share the same program representation & None & Specific (collision exhibited); none \\
Survey Line \code{anngWGr} & 9 / 10; exhaustive oracle & Omitted history: only block-structured histories represented, and the optimal history is not one & None & Specific (history omitted); none \\
\midrule
The Mysterious Land \code{PqUjJqN}$^\S$ & 381 / 388; exhaustive oracle & Fallback: exact search abandoned above size limits & Thresholds raised & Fallback-level; strategy switch \\
Ember and Fuse \code{4RiBrgW} & incorrect on 3 of 12 inputs; exhaustive oracle & Fallback: exact enumeration abandoned above 400,000 subsets & Own exact branch, limit raised & Fallback-level; strategy switch \\
Ember and Fuse \code{PTz8NHw} & incorrect on 3 of 12 inputs; exhaustive oracle & Fallback: same, above 300,000 subsets & Own exact branch, limit raised & Fallback-level; strategy switch \\
Ember and Fuse \code{BJ5KRJ3} & incorrect on 2 of 12 inputs; exhaustive oracle & Fallback: same, above 3,000,000 subsets & Own exact branch, limit and time budget raised & Fallback-level; strategy switch \\
Ember and Fuse \code{6gSzpfg} & incorrect on 6 of 12 inputs; exhaustive oracle & Fallback: same, above 200,000 subsets & Own exact branch, limit raised & Fallback-level; strategy switch \\
\midrule
The Mysterious Land \code{cXtWhNz}$^\S$ & 382 / 388; exhaustive oracle & Fallback ran above 3,000,000 candidate states and capped its width at 20,000; no mechanism localized & None & Fallback-regime association; none \\
\midrule
Survey Line \code{ZuFaWR3} & 3,084 / 3,107; constructed plans, verified & Unlocalized: verified permitted plans beat the output; no responsible representation or transition identified & None & Unlocalized; none \\
\bottomrule
\end{tabularx}
\caption{Independently verified witnesses for the fifteen confirmed programs, all accepted by the original verifier. Rows are grouped by the evidence on mechanism: specific defect with a localizing edit; specific defect without an edit; fallback-level with a strategy switch; fallback-regime association; unlocalized. The second column gives the program's output against the independently established comparison value (or the number of failing inputs) and its basis: a proof or an exhaustive oracle, which fix the optimum, or a permitted plan rescored by a statement-derived simulator, whose value shows only that the output is not optimal; the evidence table (Appendix~\ref{app:ledger}) gives the full evidence. The last column records two separate properties, defined in Section~\ref{sec:selection}. ``Unbounded'' removes a restriction; ``to the witness'' raises it enough for the tested input. A restoring edit does not show that the edited program is correct on all inputs. $^\dagger$The judgment depends on a declared interpretation of an ambiguous task statement. $^\ddagger$These small witnesses are within the stated limit, although feasibility at the stated maximum remains unestablished for the reference and the tested programs. $^\S$The task states no input limits; the witness meets the study's operational 30\,s feasibility standard (Section~\ref{sec:selection}).}
\label{tab:card}
\end{table*}

Two further programs are treated as supplementary, not confirmed. School Manager \code{thWePv5} returns an incorrect value on a 17-stop input, but the reference solution supports at most 10 stops, so the admissibility of that input is unresolved and the program is excluded from the confirmed cases (Appendix~\ref{app:hidden}). Ember and Fuse \code{kTCc33U} disagrees with a C++ solution of the task only under that solution's tie rule; because that solution has not been verified to be the reference solution in the task package, the program is also supplementary. Appendix~\ref{app:ledger} lists the fifteen confirmed programs and School Manager, with their routes.

\subsection{Unsafe retention: caps, beams, and search budgets}\label{sec:retention}
\begin{figure}[t]
\centering
\includegraphics[width=\columnwidth]{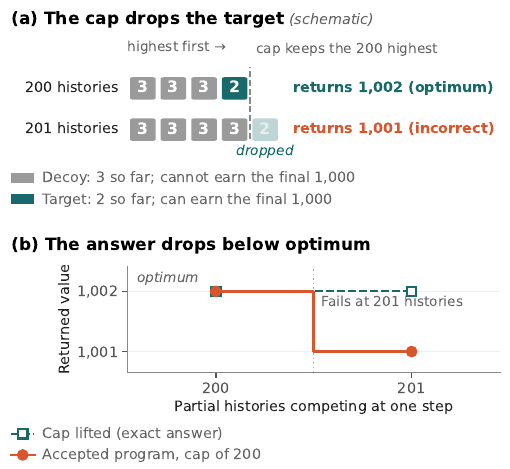}
\caption{A retention cap can discard the history needed for the optimum. In \task{Twin Echo Relay}, the program keeps the 200 histories with the highest current scores. (a) Only the target history can reach the final high-value checkpoint. Each decoy has a higher current score. Four slots represent the 200 retained histories. (b) With 200 competing histories the program returns the proved optimum, 1,002. With 201, it drops the target and returns 1,001. Removing the cap restores 1,002 on these witnesses. The horizontal axis counts histories at the critical frontier, not input length.}
\label{fig:twin}
\end{figure}

Twin Echo gives a controlled boundary: within the constructed family the cap-200 program returns the exact value until the number of competing histories exceeds 200, then loses the unique history required for the optimal continuation (Figure~\ref{fig:twin}). The proof identifies the discarded optimal history, and changing only the cap restores the optimum on this witness. Two other accepted Opus programs return the proved 1,002 on the three tested members of the family (200, 201 and 400 decoys, giving 201, 202 and 401 competing histories) and pass the suite; the cap-lifted copy of \code{gb5QFNc} passes 13 of the 15 hidden tests and times out on the other two (hidden tests 14 and 15). Lifting the cap localizes the incorrect answer on this witness, but does not yield a program that passes the original hidden suite. In the draft suite of the task, those two tests exceed the stated limit (Appendix~\ref{app:hidden}).

A similar failure occurs in \task{Genetic Research Trait Selection}, where the program retains at most 4,096 frontier states. The task is a tree-selection optimization in which branch choices create distinct trait masks that can affect a later bonus. With 10, 11, and 12 branches, the frontier stays at or below the cap and the program returns the proved optima. At 13 branches, the branch choices generate 8,192 distinct masks. The program discards a state with no traits and a low current value; that state becomes optimal once a final high-value node supplies all the traits. It returns 1,149 instead of the proved 1,156. Raising only the cap to 16,384 restores 1,156.

In both tasks, the constructed family locates where pruning first produces an incorrect answer. In the directly exhibited Twin Echo and Genetic Research cases, the program represents the relevant history before pruning it without a sound dominance argument. The constructed inputs for The Mysterious Land ($2^{22}$ states against 4,000,000) and Ember and Fuse (705,432 and 5,200,300 subsets against thresholds of 200,000 to 3,000,000) cross each program's limit; crossing the threshold tells us where to look for errors, but does not by itself show that the program returns an incorrect answer.

Two further retention cases have restoring edits but no measured frontier comparison. Swap Values \code{z2q3JRk}, whose search budget covers only 166 of the witness's 1,800 start vertices, returns 31,339 against the exhaustive 31,383 (under a declared reading of the statement), and raising only the budget restores 31,383. Survey Line \code{6DNda5T} keeps the 6,000 best states and returns 11,003,014 on a 12-round witness, against a permitted plan with score 12,001,014 rescored by a simulator written from the statement (Section~\ref{sec:proving}); raising only the beam to 20,000 returns that value.

\subsection{A transition that violates the module-count constraint}\label{sec:transition}
In \task{Ember and Fuse}, \code{R6DG7sj} switches from exhaustive enumeration to a beam search with local search above 300,000 subsets. During local search, a stale index lets an update expand a required ten-module set to fifteen. The program returns 44,079 on a witness with an exhaustive optimum of 39,375. Adding a guard to that update restores 39,375.

Pruning alone cannot produce an answer better than the optimum if the remaining solutions are feasible and scored correctly. Such an output instead suggests that the program evaluated an invalid solution or computed its value incorrectly. The discrepancy does not, by itself, distinguish these possibilities.

\subsection{Insufficient representations: merged and omitted histories}\label{sec:collision}
On the six-slot \task{Twin Archive Audit} witness, \code{QbzoN8J} cannot distinguish two histories after round 1. One acts on slots 5 and 6, far ahead of the scoring frontier, and leaves a block parked there. The other makes no move. The program stores identical fields for the two histories, but their residual optima are 9 and 11, respectively. The histories therefore violate Eq.~\eqref{eq:sufficient}. The program returns 17 on this minimization task, whose exhaustive optimum is 16 (Appendix~\ref{app:hidden}).

Survey Line \code{anngWGr} fails differently: its representation coverage is incomplete, and Eq.~\eqref{eq:sufficient} is not violated (Appendix~\ref{app:hidden}). Its state is (last blueprint gap observed on each line, scheduling slack), and every history it can name observes a blueprint gap at every position. The unique optimal plan on the four-round witness first inspects an erased, zero-length interval, so that one gap can be inspected three times later. The erasing history and a history that instead observes a zero-valued blueprint gap have the same immediate score but residual optima 8 and 6, respectively; the program can represent only the second. The best total over the histories it can name is 9, its output, against the optimum 10. The erasing history has no state at all, so this is an omitted history rather than a collision.

\subsection{Inadequate fallbacks and unlocalized errors}\label{sec:wider}
Six additional programs have evidence only at the level of a fallback or its activation: two Mysterious Land programs and four Ember and Fuse programs, each of which switches from exact computation to an approximate fallback above a size threshold. For \code{PqUjJqN} and the four Ember and Fuse programs, raising the threshold to use the existing exact branch restores the independently established witness value. The restored value shows the fallback to be inadequate on those inputs without isolating its internal defect. An output above the permitted maximum also cannot be explained by deleting feasible alternatives alone (Section~\ref{sec:transition}). For \code{cXtWhNz}, the witness activates the fallback and produces 382 rather than the exhaustive optimum of 388; no intervention was tested.

The confirmed archive witnesses satisfy the operational feasibility criterion of Section~\ref{sec:selection}: an exact computation finishes within the 30\,s limit. On those inputs, therefore, the observed resource constraint did not require an incorrect fallback answer. Appendix~\ref{app:hidden} reports the witness and replay timings.

One program, \code{ZuFaWR3}, is independently falsified but remains mechanistically unlocalized: verified permitted plans beat its output, and no merged pair, omitted history, or transition has been exhibited (Section~\ref{sec:zufa}).

\subsection{Summary of diagnostic evidence}\label{sec:rq1-synthesis}
The directly diagnosed retention and representation failures lose information that affects a later decision: the last two checkpoints in Twin Echo, a trait mask in Genetic Research, a parked block in Twin Archive, or an erased interval in Survey Line. The transition defect in Ember and Fuse instead creates a module subset that the task rules forbid.

\section{RQ2: why the original verifiers accepted incorrect programs}\label{sec:rq2}
We next investigate why the original hidden tests accepted these incorrect programs. We first examine whether the tests reached the decisions implicated in the failures and, when they did, whether those decisions affected the output (Section~\ref{sec:why}). We then apply a uniform testing protocol to programs on the diagnostic tasks (Sections~\ref{sec:protocol} and~\ref{sec:rate}), examine the agents' own tests and the LLM judges (Section~\ref{sec:agenttests}), and audit the reference solutions, task statements, and replay environment (Section~\ref{sec:verifiers}).

Throughout, we distinguish executing a restriction from exposing its consequences. Instrumentation can establish whether a restriction ran, and a witness establishes that an output is incorrect; connecting the two requires further evidence, such as an edit that changes the witness result or a comparison of attainable values before and after pruning. Random tests and the uniform protocol use different input sequences and budgets; we report their results separately.

\subsection{Hidden tests did not reach the restrictions or their consequences}\label{sec:why}
\begin{figure*}[t]
\centering
\includegraphics[width=\textwidth]{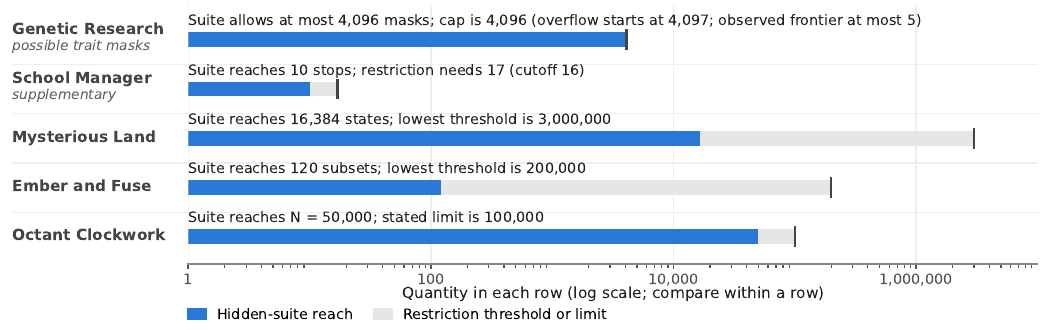}
\caption{Hidden-suite reach (blue) against the relevant restriction threshold (gray; dark tick at the threshold), on a logarithmic scale. Quantities differ between rows and should be compared only within a row; each row labels its own quantity and threshold. Where programs on a task have different thresholds, the lowest is shown. For Genetic Research, the blue value bounds the possible trait-mask space; the observed frontier never exceeds five masks. School Manager is supplementary and is not among the fifteen confirmed cases. Twin Echo is omitted because, in the draft suite of the task, its two largest hidden tests exceed the stated limit.}
\label{fig:reach}
\end{figure*}

We replayed every confirmed program on its original hidden suite under the original 30\,s per-test limit. Table~\ref{tab:hidden} reports the replay of every confirmed program except \code{ZuFaWR3}, which passed all 15 hidden tests on replay, the slowest in 1.34\,s. We measured statement coverage for thirteen of the fifteen programs (Appendix~\ref{app:hidden}). Twelve of the fifteen programs carry a size-triggered restriction; the exceptions are the two insufficient-representation programs, \code{QbzoN8J} and \code{anngWGr}, and \code{ZuFaWR3}. Among the twelve we observed two patterns. In eight, none of the hidden tests activated the restriction. Genetic Research's cap is 4,096 trait masks, $2^{12}$, and no hidden test has more than 12 traits, so the initial 4,096-mask cap cannot bind. The hidden runs also finished before the first timed cap reduction (Tables~\ref{tab:coverage} and~\ref{tab:hidden}). The Mysterious Land's hidden tests reach at most $2^{14}=16{,}384$ candidate states, counted as $\prod_L(c_L+1)$ with $c_L$ the multiplicity of block length $L$, against an admission threshold of 4,000,000 (3,000,000 for \code{cXtWhNz}, whose fallback then caps its width at 20,000). Ember and Fuse's largest hidden test has $\binom{N}{S}=120$ permitted subsets against fallback thresholds of 200,000 or more. Instrumented coverage confirmed that none of the eight restrictions executes. Because we chose the instrumented branches from the diagnoses, this confirms known targets for boundary testing; it does not discover new ones. Generating boundary inputs found four of these programs. Figure~\ref{fig:reach} shows how far each suite falls short of its target.

In the other four programs, the restriction executed during hidden testing, but the programs still returned the expected outputs. For these size-triggered faults, executing the restricted branch is necessary for exposing the error but not sufficient; coverage alone is a weak indicator of test effectiveness \citep{inozemtseva2014coverage}. Execution is confirmed as follows: Swap Values' budget admits 300 of 1,000 start vertices on seven of the twelve large hidden tests, with the remaining five returning before the restriction; both Twin Echo caps bind on hidden inputs; and Survey Line \code{6DNda5T}'s beam truncation, its one size-triggered branch, executes on the hidden suite according to the protocol's coverage measurement.

Table~\ref{tab:random} reports random comparisons for all fifteen programs. Fourteen disagreed with a reference that was usable at the tested sizes. Genetic Research's three discrepancies are unadjudicated because its reference is incorrect on some inputs (Section~\ref{sec:verifiers}).

Observed discrepancy frequencies against the reference solutions span a wide range across the task-specific generators, from 1 of 800 inputs (\code{anngWGr}) to 29 of 30 (\code{PqUjJqN}); Table~\ref{tab:random} in Appendix~\ref{app:hidden} gives every row. The range includes the unadjudicated Genetic Research row (3 of 200). These are disagreement frequencies with the reference solutions among the fifteen selected programs, not rates for coding agents in general. Branch execution alone does not explain the difference: some programs that execute their restrictions on hidden inputs still disagree with the reference only rarely under random testing.

\subsection{A uniform retrospective testing protocol}\label{sec:protocol}
We applied the same four checks to all 92 recoverable programs on the eight diagnostic tasks: 81 from the initial grid of runs and 11 from the later reruns. Each program on a task received the same applicable inputs, subject to the stopping rule below.
\begin{enumerate}[label=\arabic*.]
\item Replay the hidden suite with a 30\,s limit per case.
\item Test 40--60 seeded small instances per task, on which the reference was checked against an exhaustive oracle.
\item Compare outputs with the reference on up to 150 instances from a fixed task-specific random sequence, with a 30\,s limit per instance. Stop after three timeouts or three execution errors. Inputs remain within the stated limits; Twin Echo uses smaller sizes because the reference does not support testing at the stated maximum.
\item Apply the task's fixed witness sets, including witnesses constructed after inspecting some programs.
\end{enumerate}
Shared-game discrepancies used to establish confirmed errors were independently checked by the plan constructor (Section~\ref{sec:proving}). Appendix~\ref{app:protocol} distinguishes the adjudications made during the uniform protocol from the separate verification of all 156 reported disagreement instances.

Programs that return incorrect outputs are reported separately from those that fail to finish within the time limit. A program is \emph{not falsified} when none of its completed checks in (1)--(4) detects an output discrepancy; this is an operational agreement label. It does not prove correctness. A reference discrepancy is a detection signal; a confirmed error additionally requires the independent adjudication of Section~\ref{sec:proving}. A program \emph{met tested resource limits} when it finished every hidden test and every random instance at the stated size within the limit; a finite set of trials does not establish feasibility across the input domain. Checks (1)--(3) use program-independent inputs, whereas the fixed witnesses of check (4) include some built from inspected programs.

We also flag a conditional when it compares against an integer constant of at least 10 and its body never executes on the inputs used for coverage (the \emph{heuristic coverage flag}). The flag identified none of the six independently falsified programs and six of the other 46 accepted programs. We use it to select cases for follow-up.

\subsection{Detection by protocol component}\label{sec:rate}
\begin{figure*}[t]
\centering
\includegraphics[width=\textwidth]{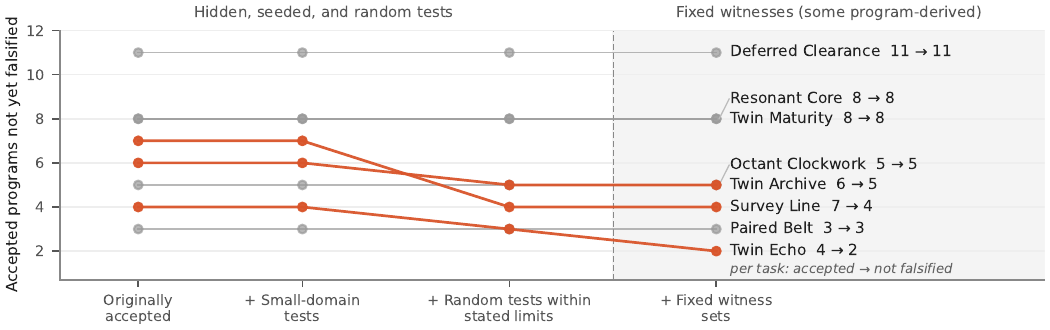}
\caption{Additional checks falsify six of the 52 originally accepted programs among the 92 recoverable programs on the diagnostic tasks. Each line represents a task; orange marks the three tasks with falsified accepted programs and gray the five with none. Left to right, a program drops out of the count at the first check on which its output disagrees with the reference or fails a fixed witness. Counts track output discrepancies, not resource completion, and the initial count is original verifier acceptance rather than successful replay. Random testing used the stated limits except for Twin Echo, which was tested below them. The fixed-witness stage includes retrospectively constructed tests (Table~\ref{tab:protocol-wrong}). Only the cap-200 Twin Echo program drops out for the first time at the fixed-witness stage.}
\label{fig:designs}
\end{figure*}

Of 52 accepted programs, 46 were not falsified by the evaluated checks and 6 were shown to be incorrect: Twin Echo \code{gb5QFNc} and \code{8QPVLV2} (frontier caps of 200 and 120), Twin Archive \code{QbzoN8J} (a merged history), and Survey Line \code{anngWGr} (an unrepresentable optimal history), \code{6DNda5T} (a beam of 6,000), and \code{ZuFaWR3} (unlocalized). All six occur in two of the six distinct games: Twin Echo and the game shared by Twin Archive, Survey Line, and Paired Belt.

\code{ZuFaWR3} was found only by random testing (Section~\ref{sec:zufa}). Figure~\ref{fig:designs} shows, task by task, how many accepted programs remain not falsified as the checks accumulate, and Table~\ref{tab:protocol} gives the final counts.

We report resource completion in a separate column. Four of the five accepted Octant programs and two Resonant Core programs exceed 30\,s on random inputs at the stated size ($10^5$ and $5\cdot10^4$) under replay. For Twin Echo, resource feasibility at the stated limit remains unestablished, because at $N=10^5$ on two-sided inputs the reference produces no output on 5 of 6 instances and no tested program finishes within the limit on any instance at that size (Appendix~\ref{app:hidden}).

\begin{table*}[t]
\centering\footnotesize
\setlength{\tabcolsep}{6pt}
\begin{tabular*}{\textwidth}{@{}l@{\extracolsep{\fill}}rrr@{}}
\toprule
\textbf{Task} & \textbf{Accepted} & \textbf{Not falsified} & \textbf{Met tested resource limits}\\\midrule
Twin Echo Relay & 4 & 2 & unestablished\\
Twin Archive Audit & 6 & 5 & 6\\
Survey Line Reconstruction & 7 & 4 & 7\\
Paired Belt Scoring & 3 & 3 & 3\\
Twin Maturity & 8 & 8 & 8\\
Deferred Clearance & 11 & 11 & 11\\
Resonant Core & 8 & 8 & 6\\
Octant Clockwork & 5 & 5 & 1\\\midrule
All & 52 & 46 & ---\\
\bottomrule
\end{tabular*}
\caption{Outcomes of the uniform follow-up checks on the 52 originally accepted programs on the eight diagnostic tasks: six are falsified, 46 are not. ``Not falsified'' means no output disagreement was found among completed hidden, seeded, random (up to $R=150$, with early stopping as described in Section~\ref{sec:protocol}), or fixed-witness checks, not that a program is correct. Five accepted programs stopped early and had no disagreement on the inputs they completed. ``Met tested resource limits'' counts programs that finished all evaluated hidden and random inputs within 30\,s at the tested sizes. Twin Echo's resource status is \emph{unestablished}, not zero, so its total is left blank (Section~\ref{sec:rate}). The heuristic coverage flag and the outcomes for all 92 programs appear in Appendix~\ref{app:protocol}.}
\label{tab:protocol}
\end{table*}

Random testing caught five of the six incorrect programs in this draw, a retrospective count rather than a detection rate for new programs. Catch frequencies vary substantially across the known defects, and the rarest estimates rest on single observations.

Across five random sequences of 150 shared-game inputs each (Appendix~\ref{app:protocol}), \code{QbzoN8J} had 0, 2, 3, 3, and 5 discrepancies. None of the five sequences exposed \code{anngWGr}. Sequences from the same generator can therefore differ in what they catch.

\subsection{Agent-written tests and LLM judges}\label{sec:agenttests}
We examine two further sources of verification evidence from the agent runs: the agents' own tests and checkers, and the LLM judges' scores of how well each program follows the agent's stated implementation plan.

We recovered the files written in 36 runs on \task{Distances of Tree, Again!} (Distances below), Twin Echo Relay, and Max Or Min Tree. We checked whether each available checker returned the exact or insufficient-abstraction value on a diagnostic witness, and whether any literal input run by the agent distinguished those abstractions. The recovered files contain 158 literal instances, 57 unique. Of the 43 evaluable under both abstractions (7 from Distances and 36 from Twin Echo; the Max Or Min files contain no literal input in the task's format), none distinguishes them. On Max Or Min, one of eight classifiable checkers returns the exact value, one the insufficient-abstraction value, and six are classified as other. These 36 runs do not estimate the general reliability of agent self-testing.

On Distances, six of eleven classifiable checkers, from four runs, return the value obtained by pooling vertices by depth while ignoring branch identity. One returns the exact value; four are classified as other. All four runs with an incorrect checker submitted the pooled program and were rejected. A separate audit generated 80 trees, 61 of them with $n\ge6$, and found that 49 of those 61 distinguish the pooled abstraction from the exact oracle (none of the 19 smaller trees does). On those audit inputs, a correct checker distinguishes the abstractions; what it would have found on the agents' own generated inputs is not established.

On Twin Echo, the three classifiable checkers, from two runs that did not produce a capped program, return the exact witness value (two further checker scripts timed out on the witness). None of the 36 unique literal inputs, recovered from eight of the twelve runs (including those two), separates the cap-200 program from its cap-lifted copy. No literal inputs were recovered from the runs that produced the two capped programs, we did not evaluate the literal inputs against the cap-120 program, and we recorded only counts and classifications of the literal inputs, not the inputs themselves or their sizes.

\phantomsection\label{sec:judges}Three large language model (LLM) judges graded 62 of the rubric's 120 items on the 67 archive tasks, so each LLM-scored item carries three binary scores; a two-of-three majority gives the item score. The rubric also contained a question about preserving future-relevant information, which the judges did not score. The diagnostic tasks were not graded, so the six confirmed programs there have no judge evidence and this subsection concerns the other nine.

Nine of the ten graded programs (the nine confirmed programs and the supplementary School Manager program) received a mean score of 1.00 on whether the implemented state matches the intended state, and all ten received 1.00 on whether the implemented transitions match the derivation. The 365 accepted archive programs outside the 13 restriction-flagged programs, which are not themselves verified correct, averaged 0.99 on each (Appendix~\ref{app:judges}). One judge identified the frontier truncation in Genetic Research and was outvoted on the state-match question.

These scores measure agreement with the stated implementation plan, not the adequacy of the plan's state representation. Whether judges asked directly about state sufficiency would detect these failures is untested. Prior work examines presentation sensitivity and overt reward hacking in code evaluation \citep{jiang2026codejudgebench,gabor2025evilgenie}. Appendix~\ref{app:judges} reports the three judge configurations, the any-judge rule, and, separately, checks of the auxiliary complete-failure labels.

\subsection{Reference, contract, and replay limitations}\label{sec:verifiers}
Reference-based comparisons and verifier verdicts depend on the reference solutions, suites, and task statements, even though the confirmed incorrect outputs are independently established. Auditing those components is therefore part of RQ2. Three limitations affect the interpretation of these measurements; Appendix~\ref{app:audit} gives the full audit of the thirteen audited tasks.

First, Genetic Research's reference solution is incorrect on 41 of 300 random small instances against brute force, while the accepted program is correct on all 300; using that reference to generate expected outputs on those failing inputs would produce incorrect tests. The program's error therefore rests on the proved witness family alone, and the reported random tests did not independently establish it.

Second, two references fail resource checks within their stated input limits: Twin Echo's reference produces no output on five of six evaluated two-sided inputs at $N=10^5$, and Twin Maturity's aborts or exhausts memory on 129 of 279 random inputs within the stated constraints. Both fail the reference-quality gate. Appendix~\ref{app:hidden} reports the full Twin Echo timings and the tested programs' outcomes.

Third, verifier outcomes change under replay in a different execution environment (Appendix~\ref{app:time} describes the environment): we replayed 92 programs under the original 30\,s limit. Of the 91 with an original verdict, seven changed outcome: five rejected programs passed and two accepted Octant programs timed out (Appendix~\ref{app:audit}).

We also classified 86 route--task combinations in which one route failed every run and another succeeded. We attributed 25 primarily to contract interpretation and 8 to state defects. We adjudicated these labels; they are not proved false negatives. The fifteen confirmed programs do not depend on them: fourteen are incorrect under every reading we considered, and the one that depends on a declared reading is marked. Appendix~\ref{app:audit} gives the audit table (Table~\ref{tab:audit}) of reference defects, contract ambiguities, suite reach, and replay-dependent verdicts; the other primary explanations of the 86 cells (closure, other semantic errors, and unresolved or no-solution cases) are in Appendix~\ref{app:routes}.

\section{RQ3: recurring failures and retrospective discovery}\label{sec:recurrence}
We next examine whether similar state errors occur in independently generated programs, whether they recur across different presentations of the same game, and whether tests developed for one program detect errors in others. These comparisons reveal recurring failures; none measures how reliably the diagnostics would find errors in newly generated programs.

\subsection{Recurring state failures across generated programs}\label{sec:recur}
Applied to every program on Twin Echo Relay, the family built from \code{gb5QFNc} falsifies exactly one other program: the second accepted program, which keeps 120 histories and which the lexical screen had not flagged. The two other accepted programs and all eight programs rejected only for timeouts return the proved 1,002 on the same three members of the family (200, 201 and 400 decoys). On Paired Belt Scoring, a witness built from three rejected Fable programs also falsifies three rejected programs from two other routes (two Opus programs return 81 where the optimum is 84, and one Gemini program returns 85); all three accepted programs pass both fixed witnesses. These applications are retrospective: the families were fixed before the programs were checked, but the program pool was not frozen in advance.

Witnesses can also be generated from a program's own limits. An explicit size threshold can identify a regime for boundary testing, although constructing valid inputs in that regime may require understanding the task and the threshold expression. The lexical screen matched 102 of the 378 accepted archive programs. Manual review identified 13 restriction flags, while two additional cases remained unverified. Of the 13, we followed up the eight not covered by hand audits, using generated boundary inputs or existing witnesses where an oracle was available. Four Ember and Fuse programs from three routes fail on 2 to 6 of 12 valid inputs generated just past their own limits, small enough for an exhaustive oracle. On all 14 incorrect program--input pairs, the program's own exact branch returns the oracle value once its threshold is raised.

A fifth program failed an existing witness, two others executed the flagged branch and returned the expected answer on the tested inputs, and the remaining program had no oracle for follow-up. With the five hand-audited programs, 10 of the 13 are falsified (one of them, School Manager, is supplementary; Appendix~\ref{app:hidden}).

Rejected programs supply secondary evidence of the same kind. In the task \task{Distances of Tree, Again!}, the audited counting method selects sets of $K$ vertices subject to the task's distance condition. For $K\ge3$, it must distinguish branches as well as depth. In the smallest example, nodes 3, 4, and 6 all lie two edges from node 1, but 3 and 4 share a branch. Pooling the depth-two vertices without retaining branch identity therefore admits the invalid triple $\{3,4,6\}$. No confirmed program comes from Distances. On 80 small trees from a fixed-seed generator, 49 distinguish the pooled abstraction from the exact oracle. Nine of ten rejected artifacts across all four routes match the pooled output on all 49, while both accepted Sol artifacts match the oracle.

The three presentations of one game produced different observed failure patterns: one accepted-but-incorrect program on Twin Archive, three on Survey Line, none on Paired Belt. On Paired Belt, eight rejected programs have observed output discrepancies, and one additional program has no grade. Three rejected Fable programs and two rejected Opus programs return the same value as a search that forbids parking a crate ahead of the scoring frontier. All five return 81 on a six-crate witness whose exhaustive optimum is 84.

Whether these differences are attributable to presentation is untested. Identical programs were not run on equivalent presentations, and uncontrolled differences between the generated programs could also explain them; attributing the differences to presentation would need a controlled study with matched generation conditions.

\subsection{An uninspected program exposed by random testing}\label{sec:transfer}
\label{sec:zufa}Random testing also exposed an accepted Survey Line program, \code{ZuFaWR3} (Fable), that had not been inspected during the earlier audits. The program passed the seeded tests and all fixed witnesses. It also returned the exact value on all 729 three-round instances with gaps in $\{0,1,2\}$. It was found only when the protocol applied random testing at the stated limit, which produced discrepancies with the reference on 6 of 150 instances. For all six, the independent forward simulator verified a permitted plan that attains the reference's score and outperforms the program's output.

\section{Discussion}\label{sec:discussion}
In eight programs, we identified a specific state defect in how the program represented, updated, or retained its state. Targeted edits provided additional evidence in six of these cases. The examples suggest that tests should make the consequences of an incorrect state decision observable, rather than merely execute the relevant code. The verifier audit also identifies limitations in references, suites, and task statements.

\subsection{Design principles for state-aware verification}\label{sec:checklist}
The following recommendations concern task design, reference validation, and program testing. We derived them from the case studies and the archive audit (Section~\ref{sec:verifiers}).
\begin{enumerate}[label=\arabic*.]
\item \emph{Settle the statement before the run.} An ambiguous task statement can make verifier acceptance depend on an unstated interpretation rather than on program correctness. Such a statement can lead the verifier both to reward some incorrect programs and to reject some correct ones. Across the 67-task archive, which extends beyond the seven tasks, we attributed 25 of 86 complete-failure cells primarily to a contract reading rather than a state defect; we adjudicated these explanations and did not verify them independently. Among the seven, the four archive tasks state no input limits, and two of them carry a further ambiguity: an ambiguous phrase in Swap Values, and a modulo of a negative value, language-dependent, in Ember and Fuse. Before evaluation, reconcile the statement, input format, and samples. Check each hidden input against the published limits and its expected output against the agreed interpretation.
\item \emph{Check reference outputs and resource feasibility.} Because the reference solutions supply expected outputs and support exploratory comparisons, check them against independent small-domain oracles and evaluate their runtime at the stated maximum; where a task states no limit, time it at the size at which a program's restriction begins. Three of the seven tasks have reference limitations: Genetic Research's reference is incorrect on 41 of 300 small instances, Twin Echo's produces no output on 5 of 24 large two-sided inputs and exceeds the 120\,s cap on one more, and The Mysterious Land's exceeds the verifier's 30\,s on every tested instance with 22 distinct lengths (five random instances and the witness; Appendix~\ref{app:audit}). An incorrect or infeasible reference can misjudge a program, but it does not by itself prove the program incorrect: the two Twin Echo programs are incorrect at $N\le2{,}000$, where the reference runs, and the same reference cannot adjudicate $N=10^5$.
\item \emph{Let the suite reach the restriction.} A size limit in a program names the input regime where it binds, so a hidden suite whose largest tests stay below that regime leaves the branch untested. Instrumented branch coverage of accepted programs reveals such gaps, and an unexecuted size-triggered branch should prompt a boundary test. For eight of the twelve programs with a size-triggered restriction the branch never ran on the hidden suite, at 53--88\% statement coverage. Four programs passed despite executing the restriction. Three had no size-triggered branch to flag. The protocol's heuristic coverage flag, a narrower syntactic screen, flagged none of the six incorrect programs on the diagnostic tasks (Section~\ref{sec:protocol}).
\item \emph{Test whether discarded information can matter later.} Reaching a pruning limit is not enough if the discarded histories cannot change the answer on the tested inputs. For representation and retention (Section~\ref{sec:defs}), construct histories that differ in a way the future can exploit, then supply a continuation that makes that difference decisive; such tests can be designed from the task's state requirements before any generated program is inspected. In Twin Echo the retention caps executed on the hidden suite without changing an answer, and the constructed witnesses exposed them by making a discarded history necessary for the optimum. Transitions need a different check: Ember and Fuse's \code{R6DG7sj} enters an impermissible configuration when its update step violates an invariant, so test directly whether each update preserves the task's invariants.
\item \emph{Account for what random testing can miss.} The observed discrepancy frequencies span orders of magnitude: eleven programs disagree with the reference on at least 1\% of inputs (setting aside the unadjudicated Genetic Research row), but \code{gb5QFNc}, \code{8QPVLV2}, and \code{anngWGr} only on one in 600 to 800 (one discrepancy each, and one instance exposes both Twin Echo programs). The single-discrepancy observations provide too little evidence to choose a reliable detection budget for these rare failures. Because a defect's catch rate is unknown until it is found, choose budgets with pilot tests against known defect families, not by reusing these retrospective catch frequencies.
\item \emph{Adjudicate disagreements independently; give a relaxed reference a constructor.} When the reference is an unproved relaxation, a disagreement with it does not by itself establish that the program is incorrect: the Twin Archive and Survey Line references are relaxations of unproved tightness. A verified permitted plan that outperforms the program's answer proves the program nonoptimal without requiring the reference to be globally correct, and for the four confirmed programs on these tasks it settled 156 program--input comparisons with verified plans (54 for \code{QbzoN8J}, 1 for \code{anngWGr}, 95 for \code{6DNda5T}, and 6 for \code{ZuFaWR3}), as well as the separate 12-round witness for \code{6DNda5T}.
\end{enumerate}

\subsection{Open questions and prospective experiments}\label{sec:prospective}
We propose a prospective evaluation of the checks, an agent repair experiment, and a controlled training comparison (Table~\ref{tab:open}). Appendix~\ref{app:design} describes candidate benchmark tasks.

A prospective evaluation would freeze tasks and checks before generating programs, run them uniformly on fresh models under the same agent scaffold, and report verifier acceptance against the not-falsified and met-tested-resource-limits outcomes per model and task. A separate retrospective extension could test the 378 accepted archive programs with fixed random-testing procedures, provided suitable input generators and reliable reference checks are available; applying the complete state-validity protocol would additionally require task-specific state specifications and witness families. In the repair experiment, we would return each witness to the agent that wrote the program and test whether its revision also corrects held-out instances requiring the same state distinction. This experiment is motivated by two revision episodes observed in the agent transcripts: one added a missing distinction to its representation, while another improved the program's output on a witness (Appendix~\ref{app:time}). A separate training experiment could test whether false-positive verifier rewards affect subsequent coding performance, and whether providing information about the violated invariant and the resulting counterexample changes how agents construct program state.

Research on reward hacking studies the relationship between proxy rewards and the underlying objective \citep{skalse2022defining}. Studies of code evaluation examine how test suites and verifiers can pass incorrect programs \citep{zhao2026specbench,zhong2026impossiblebench,rajan2026auditing,helff2026gaming,zhang2026leaky}. Their effects on learning require separate experiments. Existing studies examine different noise structures, tasks, and training settings and report different effects \citep{plesner2026imperfect,shao2026spurious,egashira2026delay,kwa2024catastrophic}; our static program audit does not resolve those differences.

\begin{table}[t]
\centering\footnotesize
\setlength{\tabcolsep}{3pt}
\begin{tabularx}{\columnwidth}{@{}>{\raggedright\arraybackslash}X>{\raggedright\arraybackslash}X@{}}
\toprule
\textbf{Open question} & \textbf{Experiment needed}\\\midrule
Can the proposed checks identify errors prospectively? & Freeze tasks and checks before generating new programs; report acceptance against the two protocol outcomes\\
Can agents repair a state representation rather than patch one witness? & Return each witness to the agent that wrote the program and test whether its repair also corrects held-out instances that require the same state distinction\\
Do false-positive rewards, or richer diagnostic records, affect learning? & A controlled training comparison\\
\bottomrule
\end{tabularx}
\caption{The questions this study leaves open and the experiment each needs. None has been run; the design details are in Appendix~\ref{app:design}.}
\label{tab:open}
\end{table}

\subsection{Limitations}\label{sec:limitations}
The correctness evidence is independent of the reference solutions; the auxiliary failure labels were assigned retrospectively (Appendix~\ref{app:oracles}).

Several independently generated programs use similarly insufficient state representations. This similarity is observed in their outputs on the witnesses; it does not show that the models arrived at those representations through the same internal process.

The diagnoses apply to tasks requiring exact answers. A cap is not itself evidence of an error: three accepted Twin Maturity programs contain caps but were not falsified by the checks. The reference solutions vary in strength (Table~\ref{tab:tasks}), and independent small-domain checks do not establish correctness throughout the input domain.

Most witnesses were constructed after inspecting the programs, and discovery procedures differed across cases.

All eleven edits restore the reported value on the witness. Four of the original programs execute the edited restriction on their hidden suite. Every edited program was timed on its hidden tests; the Mysterious Land edit was also timed on additional random inputs.

The study uses tasks from two sources within one organization, Python programs, one agent scaffold, and four model configurations whose wrappers, context allowances, output budgets, and hardware were not matched. The fifteen cases span seven tasks of one style. The prompts did not state the 30\,s per-test limit, the archive tasks omitted size limits, and some contracts remain ambiguous.

Prior publication and possible training-data contamination were not examined, and whether a language model prompted to find counterexamples would match the plan constructor or the witnesses was not tested.

The evidence establishes accepted programs with incorrect outputs and specific state defects in eight cases. Selection was retrospective, so the study does not estimate prevalence, prospective detection performance, horizon effects or effects on training.

\section{Conclusion}\label{sec:conclusion}
All fifteen programs passed their original hidden suites but produced incorrect outputs on inputs meeting the study's validity criteria. Eight have evidence of a specific representation, transition, or retention defect. Five have fallback-level evidence from a switch to an exact branch; one has only an association with an activated fallback, and one remains unlocalized. Eleven edits restore independently established comparison values on the tested inputs, without establishing global correctness.

Of the twelve programs with size-triggered restrictions, eight passed hidden tests that never exercised their restriction. Four passed even though the restriction executed. The representation cases illustrate a different gap in coverage: they have no size-triggered branch to test. Tests aimed at these state failures should construct inputs where a missing, wrongly merged, or discarded history changes the best achievable result, and check whether state updates respect the task's constraints.

The study establishes these failures and their diagnoses in a retrospectively selected set of programs. Prospective evaluation is needed to measure how often the proposed checks expose errors in new programs; estimating their detection reliability would additionally require independent correctness evidence. Controlled training experiments are needed to assess effects on learning.

\ifanon\else
\section*{Acknowledgments}

We thank Michael Bojanski, Fraser Brown, and Janine Subgang for helpful discussions on the
manuscript and for their support throughout the analysis and the release of this work. We are
grateful to the expert task authors for developing the
original archive tasks and reviewing the agent runs,
trajectories, and solutions.
\fi

\section*{Task provenance}

\ifanon
The archive tasks were hosted on a technical-assessment platform
used to screen contractors across all skills and domains.
\else
The archive tasks were hosted on WeCP, a technical-assessment
platform used by Invisible Technologies to screen contractors
across all skills and domains.
\fi
The tasks were developed with contributions from experts
selected for their competitive-programming credentials,
which were verified by
\ifanon
the institution's research team.
\else
Invisible's research team.
\fi
The expert cohort included ICPC World Finalists and Codeforces
Division 1 contestants. These experts also reviewed the original
agent runs, trajectories, and solutions.

The eight diagnostic tasks were written by one of the authors
specifically for this study, after the archive runs.
They were designed to probe working-state decisions in
dynamic-programming problems and were not drawn from the
archive's 219 candidate tasks, of which 67 were retained
(Appendix~\ref{app:denominators}).

Programs from both sources were evaluated using the same
inclusion and adjudication criteria, subject to the stated
input-validity convention for archive tasks
(Section~\ref{sec:selection}).

\looseness=-1 The Genetic Research reference solution is incorrect on 41 of 300 small instances when checked against brute force (Section~\ref{sec:verifiers}); its fifteen hidden-suite outputs are correct.

\subsection*{Code and data availability}
The study draws on task statements, hidden test suites, reference solutions, agent trajectories, judge grades, and executable audit materials. A companion package\ifanon, provided as anonymized supplementary material,\else, released under the MIT License at \url{https://github.com/invisible-tech/state-validity},\fi{} provides the materials for inspecting the seven tasks represented in the confirmed cases and examining the supporting evidence.

The hidden test suites remain held out for future evaluation. Agent trajectories, judge grades, and reference solutions are not included in the package, so analyses requiring those materials cannot be reproduced from the released artifacts alone; their results and relevant methodological details are reported in the paper. Each of the fifteen confirmed programs is identified by its extracted source code and recorded SHA-256 hash.

The provenance and independence of the correctness evidence are described in Appendix~\ref{app:oracles}.

\section*{Use of AI assistance}
Anthropic's Claude models assisted with manuscript drafting, audit-code development, reconstruction of programs from agent transcripts, and execution of audit procedures. A GPT-5.6 Sol configuration was used for the blinded second-pass assessment of failure labels described in Appendix~\ref{app:judges}.

\balance
\bibliographystyle{unsrtnat}
\bibliography{references}

\clearpage
\onecolumn
\appendix
\section{Glossary}\label{app:glossary}
This glossary gives the meaning of each term specific to this paper; standard terms such as program, run, verifier, history, frontier, pruning, and dynamic programming are used in their usual sense. Section~\ref{sec:defs} gives the formal conditions, and where an entry and a formal definition differ in wording, the formal definition governs.

{\small
\begin{enumerate}[label=\arabic*.]
\item \textbf{Programs, evaluation, and working state}
\begin{description}[leftmargin=1.2em,itemsep=1pt,topsep=2pt,font=\normalfont\bfseries]
\item[Valid input:] An input satisfying the task's stated format, domain, structural constraints, and size limits. Where size limits are omitted, we additionally adopt an operational feasibility standard: an exact computation finishes within the verifier's per-test time limit (Section~\ref{sec:selection}).
\item[Independently falsified:] A valid witness establishes that the output is incorrect without relying solely on the reference: a proof, an exhaustive oracle, or a verified permitted plan. Every confirmed program is independently falsified.
\item[Reference solution:] The program supplied with a task, which produces the expected outputs.
\item[Diagnostic task:] One of the eight tasks for which we hold the statement, hidden suite, reference solution, and a state specification.
\item[Game; presentation:] Three diagnostic tasks (Twin Archive, Survey Line, Paired Belt) present one underlying game, called the \emph{shared game}. The eight diagnostic tasks therefore contain six distinct games.
\item[State specification:] A record, derived from the reference solution, of its state representation $\phi$, its intended transitions, its compression rules and their stated justifications, and the insufficient abstractions a program is likely to try. Where the reference's global optimality is unproved, it is a diagnostic specification, not a proof that $\phi$ suffices.
\item[State kind:] A category describing information in a state specification's proposed state $\phi$ that the task may need later (for example, retained history or mode state). The kinds are our reading of the state specifications (Appendix~\ref{app:certs}).
\item[Retention restriction: cap, beam, search budget:] A limit on what a program keeps or explores. A \emph{cap} bounds the number of states kept. A \emph{beam} keeps only the highest-ranked ones. A \emph{search budget} bounds the starts or steps explored. A cap \emph{binds} when more candidates compete than it admits. A restriction triggered by input size is \emph{size-triggered}.
\item[Fallback; exact branch:] A fallback is an approximate method (heuristic, beam, or local search) to which a program switches above a size threshold, abandoning exact computation. The exact branch is the program's own exact algorithm, which runs below that threshold.
\end{description}
\item \textbf{Correctness, diagnosis, and evidence}
\begin{description}[leftmargin=1.2em,itemsep=1pt,topsep=2pt,font=\normalfont\bfseries]
\item[Future equivalence:] Two histories are future-equivalent when every continuation is permitted for both or for neither and, where permitted, has the same residual value (Eq.~\eqref{eq:future-equivalence}).
\item[Future sufficiency:] A representation is future-sufficient when any two histories it maps to one state are future-equivalent (Eq.~\eqref{eq:sufficient}). Provided the best accumulated value is retained for each merged state, this is a sufficient condition for safe merging, not a necessary one: an exact algorithm may also discard a nonequivalent history under a sound dominance argument.
\item[Representation coverage:] The representable histories include at least one optimal solution; histories may be omitted if this property is preserved.
\item[State validity:] A program has state validity when its working state preserves the ability to compute the required optimum. The obligation has three parts: an adequate representation (merging or omitting histories never loses every optimal one), valid transitions, and optimum-preserving retention. Collisions, omitted histories, transition defects, and pruning defects are diagnostic criteria that must be connected to an independently established incorrect output (Section~\ref{sec:defs}); none of them is a universal correctness criterion.
\item[State-validity defect:] A failure of any of the three obligations. Computational closure is kept separate.
\item[Collision:] Two exhibited histories that the program maps to the same state have different futures, that is, some continuation differs in permissibility or value between them. This violates Eq.~\eqref{eq:sufficient}.
\item[Omitted history:] An exhibited optimal history has no program state, and no representable alternative attains the optimum. This establishes a failure of representation coverage. It is not a collision and not a violation of Eq.~\eqref{eq:sufficient}, which compares two represented histories.
\item[Transition defect:] An update violates the task rules or, for a permitted event $e$, computes the incorrect represented successor: $T(\phi(h),e)\neq\phi(h\cdot e)$ (Eq.~\eqref{eq:transition}). Such a defect can occur even when the state fields are sufficient.
\item[Unsafe pruning (pruning defect):] Discarding part of a frontier, without a sound dominance argument, worsens the best attainable value on a particular remaining input (Eq.~\eqref{eq:pruning}). No two histories need be equivalent. \emph{Intervention-supported unsafe retention}: a restoring edit supports this explanation, but no frontier comparison was measured.
\item[Computational closure failure:] We use this label when evidence supports the state representation on the tested domain and the program exceeds the resource limit. This is reported as a resource failure. Slowness alone does not show that the state is incorrect.
\item[Confirmed program:] A program that is verifier-accepted and shown incorrect on a valid input independently of the reference.
\item[Witness:] A valid input on which a program's output is shown to be incorrect independently of the reference: by a hand proof or an exhaustive oracle, which fix the correct answer, or by a verified permitted plan that beats the output. A \emph{future-discriminating} witness makes a lost distinction decide the answer.
\item[Permitted; permitted plan:] \emph{Permitted} means allowed by the task's rules: inputs are valid, while moves, continuations, plans, and solutions are permitted. A permitted plan is a sequence of allowed moves that also satisfies the task's start and end conditions. A permitted plan whose value beats a program's answer proves that answer nonoptimal. It does not determine the optimum.
\item[Plan constructor:] A beam search over exact game configurations that applies only permitted moves and returns one concrete plan with its value. A plan that falls short of a value is inconclusive: a better plan may exist that the search did not find.
\item[Statement-derived (forward) simulator:] A second program written from the task statement alone. It replays a plan, checks that every move is permitted, and recomputes the plan's value.
\item[Intervention:] A targeted edit used to test a proposed explanation of a failure. A \emph{witness-restoring intervention} returns the independently established comparison value on the witness. It is a but-for test, so it can miss joint causes, and restoring the witness value does not establish global correctness. Whether an intervention worked is recorded separately from how precisely the evidence identifies the defect (mechanism specificity). Interventions come in two kinds. A \emph{localizing edit} changes the responsible retention or transition decision itself. A \emph{strategy switch} raises an admission threshold so that the program runs its own exact branch instead of its fallback. A strategy switch shows the fallback inadequate on the witness without locating the error inside it.
\item[Mechanism specificity:] How precisely the evidence ties a failure to the program's state, recorded separately from intervention. A \emph{specific state defect} is a localized retention or transition decision, an exhibited merged pair (\emph{exhibited collision}), or an optimal history that no representable alternative matches (\emph{history omitted}); an exhibited defect needs no restoring edit. \emph{Fallback-level} evidence places the failure in an approximate fallback without identifying what fails inside it. A witness that only activates a visible fallback, with no intervention (\code{cXtWhNz}), is \emph{fallback-regime association} and is not treated as a mechanism. No named mechanism is shown to be the unique cause.
\item[Unlocalized (falsification only):] An independent witness proves the output incorrect, but no mechanism is assigned.
\item[Seeded domain:] For each diagnostic task, a fixed-seed set of random small instances generated without reference to any program. On it, the reference is checked against an exhaustive oracle and programs are checked against the reference.
\item[Protocol:] The fixed checks applied to every program on the diagnostic tasks: the hidden suite, the seeded domain, random testing at the stated limits (below them for Twin Echo), and the fixed witness sets.
\item[Not falsified:] No completed check detected a discrepancy against the reference or a verified permitted plan that beats the output. This operational label is not a proof of correctness; confirmed errors require independent adjudication.
\item[Instrumented branch coverage:] A replay of a program on its hidden suite that records whether a specific restricted branch (a cap, budget, or fallback) executed. It establishes whether that restriction ran, not whether running it changed an answer.
\item[Heuristic coverage flag (coverage flag):] A conditional whose test compares against an integer constant of at least 10 and whose body none of the coverage-evaluated inputs executes; these comprise the hidden suite and, for some tasks, early random inputs (Appendix~\ref{app:protocol}). It is a triage signal that calls for a witness; it is neither a correctness verdict nor part of either protocol score.
\end{description}
\end{enumerate}
}

\section{Study populations and denominators}\label{app:denominators}
We formed the archive by triage of 219 tasks that were run with the agent scaffold. Of these, 170 ran on every route; we kept the 67 on which at least one route produced an accepted program and whose statement passed the review, because only a task with an accepted program can contain an accepted-but-incorrect one. The review included an \emph{integrity screen}, a convergence test across the four routes: a task was dropped when all four routes' outputs agreed with one another and still failed the verifier. Table~\ref{tab:denominators} lists every population behind a measurement in this paper and where it is used.

\begin{table}[H]
\centering\small
\setlength{\tabcolsep}{5pt}
\begin{tabularx}{\textwidth}{@{}>{\raggedright\arraybackslash}p{2.6in}>{\raggedright\arraybackslash}X>{\raggedright\arraybackslash}p{1.15in}@{}}
\toprule
\textbf{Population} & \textbf{Size} & \textbf{Used in}\\\midrule
Runs on the 67-task archive & 804 (378 accepted, 426 rejected) & Sec.~\ref{sec:design}, App.~\ref{app:routes}\\
Archive programs reconstructed from agent transcripts & 794 of 804 & Sec.~\ref{sec:design}\\
Accepted archive programs witness-tested after the lexical screen & 13 of 378 & Sec.~\ref{sec:recurrence}\\
Reporting grid on the eight diagnostic tasks (route $\times$ task $\times$ 3) & 96 (53 passed tests) & App.~\ref{app:routes}\\
Runs on the eight diagnostic tasks (initial grid and reruns) & 105 (93 from the initial grid and the separately run Octant Clockwork, and 12 later Fable reruns) & App.~\ref{app:routes}\\
Accepted runs on the eight diagnostic tasks & 54 (the 53, plus Fable \code{ZWmdLce} outside the 96-attempt reporting grid) & App.~\ref{app:routes}\\
Reconstructed programs on the eight diagnostic tasks & 92 (52 accepted): 81 from the initial grid, 11 from the Fable reruns & Sec.~\ref{sec:protocol}--\ref{sec:rate}\\
Complete-failure route--task cells & 86 & Sec.~\ref{sec:verifiers}, App.~\ref{app:routes}\\
Runs with recovered agent tests & 36 on three tasks (43 evaluable inputs) & Sec.~\ref{sec:agenttests}\\
Confirmed programs with judge grades & 9 (10 with School Manager) & Sec.~\ref{sec:judges}\\
Tasks with replayed hidden suites & 13 & Sec.~\ref{sec:why}\\
Confirmed programs & 15 (11 with a restoring edit) & throughout\\
\bottomrule
\end{tabularx}
\caption{The study reports several distinct populations, none of which is a sampling denominator for the fifteen selected errors. The table identifies the number of runs, programs, tasks, or cases behind each ancillary measurement and the section in which it is used.}
\label{tab:denominators}
\end{table}

\section{Agent runs: timing and program reconstruction}\label{app:time}
The archive records comprise the full agent trajectories, verifier outcomes, and LLM-judge grades; programs were reconstructed from the trajectories. For the diagnostic tasks, the trajectories were used to reconstruct the 92 programs and to audit the agents' tests. Verifier outcomes exist for all but 12 of the 105 runs on the diagnostic tasks; no diagnostic-task run has judge grades.

\begin{enumerate}[label=\arabic*.]
\item \textbf{Replay environment}\par
The hidden-suite replays used a two-core machine running Python 3.13. The reported times describe that environment.
\item \textbf{Interaction times}\par
Interaction times were available for all fifteen confirmed cases: eleven from run records and four from trial summaries. All nine archive agents ended their runs with more than half of the 3,600\,s budget unused (the longest, Swap Values \code{z2q3JRk}, took 1,637\,s), while the two agents on the diagnostic tasks that wrote \code{QbzoN8J} and \code{ZuFaWR3} ran to their 2,700\,s budget. The other four (the Twin Echo and Survey Line programs on the diagnostic tasks) have no run record; their times, read from trial summaries, are 836, 1,177, 1,045, and 841\,s, all under half of the 2,700\,s budget.
\item \textbf{Program reconstruction}\par
We reconstructed submitted programs by re-executing the agents' shell commands in a clean sandbox. This recovered 794 of 804 archive programs and 80 of 82 programs from the initial grid with verifier results, confirmed by matching the hash of the submitted file.
\item \textbf{The two unprompted revisions}\par
These are the two Fable runs on Twin Archive discussed in Section~\ref{sec:prospective}. In one, the intermediate programs return 17 on the six-slot witness, the same incorrect value as the accepted \code{QbzoN8J}, and the submitted program returns the exact 16. In the other, which never submitted a program, one intermediate program repaired a representation failure and a later one a transition failure, ending at 16 on the six-slot witness.
\end{enumerate}

\section{State specifications and reference limits}\label{app:certs}
The \emph{state kinds} of Section~\ref{sec:tasks} are defined as follows. \emph{Retained history}: $\phi$ carries the identity of more than one past choice (Twin Echo: the last two accepted checkpoints), so a program that keeps only the best-scoring histories can drop the one a future constraint needs. \emph{Parked future}: $\phi$ carries an element whose value is paid at a later step (a block, gap, or crate moved ahead of the inspection point), so a program whose state describes only the current column has no state for it. \emph{Deferred effect with identity}: $\phi$ carries a pending event and the step at which it applies (Twin Maturity: an upgrade under review and its maturity). \emph{Justified compression}: $\phi$ is a strict reduction of the naive state, sufficient by an argument the state specification records (Deferred Clearance: the subset of trainings that can still change clearance). \emph{Accumulated summary}: $\phi$ carries aggregates rather than items (Resonant Core: counts and parity over a boundary). \emph{Mode state}: $\phi$ carries a discrete phase that decides which next moves are permitted (Octant Clockwork). The list is our reading of these eight state specifications, not a taxonomy from the literature; the merging principle behind it is that of state abstraction \citep{li2006abstraction}. Table~\ref{tab:certs} gives, for each of the eight diagnostic tasks, the represented state, the independent small-domain check of the reference, and its hidden-suite figures.

\begin{table}[H]
\centering\small
\begin{tabularx}{\textwidth}{@{}>{\raggedright\arraybackslash}p{1.1in}>{\raggedright\arraybackslash}p{1.2in}>{\raggedright\arraybackslash}p{1.2in}>{\raggedright\arraybackslash}p{0.9in}>{\raggedright\arraybackslash}X@{}}
\toprule
\textbf{Task (state kind)} & \textbf{Reference state representation} & \textbf{Independent small-domain validation} & \textbf{Hidden suite: cases, max $N$, reference time} & \textbf{Strength and limitation}\\\midrule
Deferred Clearance (justified compression) & (checkpoint, selected training subset) & brute force over training subsets: 2,000/2,000 at $N\le12$ & 15, 200,000, 0.12\,s & semantic derivation; independent oracle at small $N$\\
Resonant Core (accumulated summary) & stable boundary, counts, and parity & brute force over stable-boundary pairs: 2,000/2,000 at $N\le16$ & 15, 50,000, 0.06\,s & algebraic; independent oracle at small $N$\\
Paired Belt Scoring (parked future) & (turn, used, $\mathrm{src}_1$, $\mathrm{active}_1$, $\mathrm{src}_2$, $\mathrm{active}_2$) & 60/60 & 101, 22, 0.01\,s & source-trace relaxation; tightness unproved; plan constructor meets it on 58 of 60 random instances at $n=22$\\
Survey Line Reconstruction (parked future) & reversed turn, used, (src, active) per line & 60/60 & 15, 20, 0.01\,s & same relaxation (same game, time reversed); plan constructor settles every disagreement supporting a confirmed case and meets the reference on 58 of 60 random instances at $n=20$\\
Twin Archive Audit (parked future) & turn, used, (src, active) per bank & 60/60 & 15, 20, 0.01\,s & same relaxation (same game, complemented); plan constructor proves 54 of 54 reported disagreements with \code{QbzoN8J} and meets the reference on 55 of 60 random instances at $n=22$\\
Twin Echo Relay (retained history) & last two accepted checkpoints $(h,j)$ & 40/40 & 15, not established$^{e}$, 0.23\,s & semantic; with a 120\,s cap, no output on 5 and over 120\,s on 1 of 24 random two-sided inputs at $N\le10^5$\\
Twin Maturity (deferred effect with identity) & (critical point, clearance, active upgrade) & 60/60 & 15, 100,000, 0.12\,s & semantic; aborts on dense inputs within the stated constraints with hundreds of upgrades; statement and samples disagree (constraint says $\ge1$, samples use 0)\\
Octant Clockwork (mode state) & (last card, next phase) & 40/40 & 15, 50,000, 1.19\,s & semantic\\
\bottomrule
\end{tabularx}
\caption{A state specification can describe a sufficient representation without certifying the accompanying reference solution at every input size. The table records the represented state, the independent small-domain check, hidden-suite scope, and any unresolved correctness or resource limitation. Agreement on tested instances is not a global proof. The state specifications describe proposed working states, not uniquely minimal ones. The parenthesized state kind is defined above. Reference times are the maximum hidden-test wall-clock times in the hidden-suite replay, given to two decimal places from one run per case; they are specific to the replay environment (Appendix~\ref{app:time}). $^{e}$In the draft suite of Twin Echo, its two largest hidden tests exceed the stated limit, so no maximum $N$ within the contract is given.}
\label{tab:certs}
\end{table}

\clearpage
\section{Evidence for each case}\label{app:ledger}
Table~\ref{tab:ledger} gives the evidence for each case.

\begin{table}[!htbp]
\centering\scriptsize
\setlength{\tabcolsep}{2.05pt}
\begin{tabularx}{\textwidth}{@{}>{\raggedright\arraybackslash}p{1.25in}>{\raggedright\arraybackslash}p{0.42in}>{\raggedright\arraybackslash}p{0.85in}>{\raggedright\arraybackslash}X>{\raggedright\arraybackslash}p{0.95in}>{\raggedright\arraybackslash}p{1.0in}>{\raggedright\arraybackslash}p{0.75in}@{}}
\toprule
\textbf{Task (source) / run} & \textbf{Route} & \textbf{How found} & \textbf{Diagnosis} & \textbf{Program output vs verified value; basis} & \textbf{Intervention (type)} & \textbf{Specificity; intervention}\\\midrule
Twin Echo Relay (diagnostic task) \code{gb5QFNc}$^\ddagger$ & Gemini & hand audit & Pruning: keeps the 200 best partial histories by current score & 1,001 vs 1,002; proof & keep all; 1,002 (localizing, unbounded) & specific; localizing edit\\
Twin Echo Relay (diagnostic task), second program \code{8QPVLV2}$^\ddagger$ & Gemini & fixed witness family (the lexical screen had no hit) & Pruning: keeps the 120 best partial histories & 1,001 vs 1,002; proof & keep all; 1,002 (localizing, unbounded) & specific; localizing edit\\
Genetic Research (archive) \code{4qqE6mP} & Opus & hand audit & Pruning: frontier capped at 4,096 trait masks & 1,149 vs 1,156; proof & cap 16,384; 1,156 (localizing, to the witness) & specific; localizing edit\\
School Manager (archive; \emph{reported, supplementary}) \code{thWePv5} & Opus & hand audit & Exact search abandoned above 16 stops; the reference solution supports at most 10 stops & 423 vs 415 (min.); exhaustive & cutoff 17; 415 & supplementary\\
The Mysterious Land (archive) \code{PqUjJqN}$^\S$ & Opus & hand audit & Exact search abandoned above size limits; beam of 300 & 381 vs 388; exhaustive & limits raised; 388 (strategy switch, to the witness regime) & fallback-level; strategy switch\\
Swap Values On Tree (archive) \code{z2q3JRk} & Opus & hand audit & Intervention-supported retention: only 166 of 1,800 starts & 31,339 vs 31,383; exhaustive$^\dagger$ & larger budget; 31,383 (localizing, to the witness) & specific; localizing edit\\
Ember and Fuse (archive) \code{R6DG7sj} & Opus & hand audit & Transition: a stale index grows a 10-module set to 15 & 44,079 vs 39,375; exhaustive oracle (reference agrees) & guard; 39,375 (localizing, guard) & specific; localizing edit\\
Ember and Fuse \code{4RiBrgW} & Fable & cap screen, inputs past the program's own limit & Exact enumeration abandoned above 400,000 subsets & incorrect on 3 of 12 inputs; exhaustive & own exact branch, limit raised (strategy switch, to the tested sizes) & fallback-level; strategy switch\\
Ember and Fuse \code{PTz8NHw} & Fable & same & Same, above 300,000 subsets & incorrect on 3 of 12; exhaustive & same & fallback-level; strategy switch\\
Ember and Fuse \code{BJ5KRJ3} & Opus & same & Same, above 3,000,000 subsets & incorrect on 2 of 12; exhaustive & same & fallback-level; strategy switch\\
Ember and Fuse \code{6gSzpfg} & Gemini & same & Same, above 200,000 subsets & incorrect on 6 of 12; exhaustive & same & fallback-level; strategy switch\\
The Mysterious Land \code{cXtWhNz}$^\S$ & Opus & cap screen, existing witness & Fallback ran above 3,000,000 candidate states and capped its width at 20,000; no mechanism localized & 382 vs 388; exhaustive & none & fallback-regime association; none\\
Twin Archive Audit (diagnostic task) \code{QbzoN8J} & Opus & hand audit & Collision: parked and idle histories share the same program representation & 17 vs 16 (min.); exhaustive; constructed plans at $n\in[8,22]$ & none & specific (collision exhibited); none\\
Survey Line Reconstruction (diagnostic task) \code{anngWGr} & Sol & hand audit & Omitted history: only block-structured histories represented; the optimal history has no state & 9 vs 10; exhaustive & none & specific (unrepresentable optimal history exhibited); none\\
Survey Line Reconstruction, second program \code{6DNda5T} & Gemini & hand audit & Intervention-supported retention: keeps the 6,000 best states & 11,003,014 vs 12,001,014; constructed plan, verified & beam 20,000; 12,001,014 (localizing, to the witness) & specific; localizing edit\\
Survey Line Reconstruction, third program \code{ZuFaWR3} & Fable & random testing at the stated limit (the protocol) & Mechanism unassigned: verified permitted plans beat its output; no merged pair, omitted history, or transition exhibited & 3,084 vs 3,107 (and five more); constructed plan, verified & none & unlocalized; none\\
\bottomrule
\end{tabularx}
\caption{For each case, the table identifies the program, discovery method, witness result, and evidence for the diagnosis. ``Route'' is the model configuration that wrote the program. The fifteen programs other than School Manager are the confirmed cases; School Manager is supplementary (Section~\ref{sec:rq1}). All received verifier reward 1.0. ``Basis'' identifies a mathematical proof, finite-domain exhaustive oracle, or independently simulated permitted plan. ``Unbounded'' means a restriction was removed; ``to the witness'' means it was raised sufficiently for the demonstrated input. Footnote marks $^\dagger$, $^\ddagger$, $^\S$ are as in Table~\ref{tab:card}.}
\label{tab:ledger}
\end{table}

\FloatBarrier
\section{Proofs of the retention-boundary witnesses}\label{app:proof}
\begin{enumerate}[label=\arabic*.]
\item \textbf{Twin Echo Relay}\par
Checkpoints are processed in order; each has a side, numeric attributes $(A,B,C,D,L,R,Q,Z)$, and a reward; a chosen subsequence must alternate sides, and for three consecutive chosen checkpoints $(h,j,k)$, accepting $k$ requires $L_k\le A_h\le R_k$, $B_j\le Q_k$, and $C_h+D_j\le Z_k$. Construct a target checkpoint on side 0 with $A=0$ and reward 1; add $d$ side-0 decoys with distinct $A\in\{1,\dots,d\}$ and reward 2; follow them with one side-1 checkpoint of reward 1, and a final side-0 checkpoint of reward 1,000 whose window permits only $A_h=0$; all other constraints are nonbinding. At the side-1 checkpoint the target history scores 2 and each decoy history scores 3, yet only the target can form the profitable final triple. Because there is a single side-1 checkpoint, every permitted subsequence has at most three checkpoints; the target triple attains $1+1+1{,}000=1{,}002$, and any subsequence excluding it scores at most $1{,}001$ (the best such option starts at the side-1 checkpoint and takes the final checkpoint). Hence 1,002 is the exact optimum, independently of any program. The accepted program ranks partial histories by current score and keeps 200; with $d\ge200$ the target is the lowest-ranked of $d+1$ candidates and is dropped. With $d=199$ the frontier holds 200 candidates and the program returns 1,002; with $d\in\{200,201,400\}$ it returns 1,001 while the cap-lifted copy (the cap set to $N$, one token changed) and an exhaustive permitted-subsequence oracle return 1,002 (Figure~\ref{fig:twin}). The second accepted program keeps its 120 highest-valued histories and shows the same boundary at $d=120$.
\item \textbf{Genetic Research Trait Selection}\par
The root has value 1 and no traits. Each of its $b$ branch children has value 2 and no trait, and has a value-1 child carrying one unique trait; a final root child has value 1,000 and all $b$ traits, each worth a bonus of 10. Selected vertices must be nonadjacent. Any selection omitting the final child scores at most $1+11b$: at most 1 from the root, $b$ from trait-bearing children, and $10b$ in bonuses if the root is selected, or at most $11b$ if it is not. Selecting the final child excludes the root and supplies every trait bonus, after which each value-2 branch child is preferable to its value-1 child. Thus the exact optimum is $1{,}000+2b+10b$ ($1{,}156$ at $b=13$). Before the final child is processed, the branch choices, with the root excluded, generate $2^b$ distinct masks. Choosing the trait-bearing child in $s$ branches gives vertex value $2b-s$ and current trait bonus $10s$, for a ranking score of $2b+9s$. Every nonempty mask therefore outranks the empty mask. The program keeps the 4,096 highest-ranked masks, so at $b=13$ it discards the empty mask, whose vertex value $2b$ is the highest once the final child supplies every trait.

With $b=10,11,12$ the frontier is at or below the cap and the program returns the proved 1,120, 1,132, and 1,144; at $b=13$ (the 28-node witness), 8,192 masks exist and it returns 1,149.
\end{enumerate}

\section{Hidden-suite replay, targeted edits, and random testing}\label{app:hidden}
Section~\ref{sec:why} explains why the restriction never executes on the hidden suite for eight programs, and Table~\ref{tab:coverage} lists them. Statement coverage under the hidden suite is 53--88\% for these eight programs and 95--99\% for the three whose restriction does execute and that have a row in Table~\ref{tab:coverage}.

\begin{table}[H]
\centering\small
\setlength{\tabcolsep}{5pt}
\begin{tabularx}{\textwidth}{@{}>{\raggedright\arraybackslash}p{2.35in}>{\raggedright\arraybackslash}Xrl@{}}
\toprule
\textbf{Program} & \textbf{Restricted branch (what executes only when the restriction binds)} & \textbf{Statement coverage} & \textbf{Branch executed?}\\\midrule
Twin Echo \code{gb5QFNc} & cap 200: eviction of a history & 97\% & yes\\
Twin Echo \code{8QPVLV2} & cap 120: eviction of a history & 99\% & yes\\
Genetic Research \code{4qqE6mP} & frontier truncation to the cap & 82\% & no\\
School Manager \code{thWePv5} (supplementary) & heuristic route above 16 stops & 65\% & no\\
The Mysterious Land \code{PqUjJqN} & beam truncation / local search above the admission thresholds & 53\% & no\\
The Mysterious Land \code{cXtWhNz} & width truncation / greedy fallback & 53\% & no\\
Swap Values On Tree \code{z2q3JRk} & start-vertex restriction under the work budget & 95\% & yes\\
Ember and Fuse \code{R6DG7sj} & beam / local search above 300,000 subsets & 70\% & no\\
Ember and Fuse \code{4RiBrgW} & heuristic fallback above 400,000 subsets & 65\% & no\\
Ember and Fuse \code{PTz8NHw} & greedy + local search above 300,000 subsets & 68\% & no\\
Ember and Fuse \code{BJ5KRJ3} & greedy + local search above 3,000,000 subsets or the time budget & 69\% & no\\
Ember and Fuse \code{6gSzpfg} & greedy fallback above 200,000 subsets & 88\% & no\\
Twin Archive Audit \code{QbzoN8J} & collision (no restriction branch) & 89\% & no branch\\
Survey Line \code{anngWGr} & omitted history (no restriction branch) & 97\% & no branch\\
\bottomrule
\end{tabularx}
\caption{Several hidden suites never execute the branch in which a confirmed program changes from exact to restricted computation. Statement coverage is accumulated across all hidden tests for each replayed program. The ``Branch executed?'' column asks a narrower question than overall coverage: whether the cap-, budget-, or fallback-specific code ran at least once. A branch can execute without causing an incorrect output, so execution alone is not a test of semantic adequacy. All fifteen confirmed programs were replayed; the table reports statement coverage for thirteen of them and for the supplementary School Manager program. Survey Line \code{6DNda5T} and \code{ZuFaWR3} have no rows, and the two insufficient-representation programs have no size-triggered branch to evaluate.}
\label{tab:coverage}
\end{table}

\begin{enumerate}[label=\arabic*.]
\item \textbf{The reference solutions}\par
Each task ships with a reference solution (Task provenance). On the eight diagnostic tasks these are the references of Appendix~\ref{app:certs}; for the five archive tasks, we ran each reference solution on its hidden suite and on our witness. Four return the independently established value on the tested witness; three finish within 30\,s: Genetic Research returns the proved 1,156 in 0.01\,s, Swap Values 31,383 in 1.36\,s, Ember and Fuse 39,375 in 0.82\,s, and The Mysterious Land 388 in 72.49\,s, above the verifier limit, because the reference solution is a subset dynamic program exponential in the number of distinct lengths. The witness has $2^{22}=4{,}194{,}304$ candidate states, above the original program's threshold of 4,000,000. The edited program returns 388 in 7.06\,s. School Manager's reference solution is a Held--Karp dynamic program (an exact subset dynamic program for routing problems) with compiled-in bounds of 100 buses and 10 stops; it passes the hidden suite, whose tests have at most 10 stops per bus, and on the 17-stop witness returns 357, below the true minimum of 415; this value comes from an out-of-bounds memory read, not from a computation. The reference solution's compiled-in bound does not settle the admissibility of the 17-stop input, so \code{thWePv5} is supplementary (Section~\ref{sec:rq1}).

\item \textbf{Random testing against the references}\par
Where a reference runs within the limit at the tested size, random testing against it was applied to every confirmed program, inside each task's stated constraints or, for the archive tasks, inside the regime where the restriction activates (Table~\ref{tab:random} gives the regimes and counts). Property-based random testing provides a baseline for this comparison \citep{claessen2000quickcheck}. For The Mysterious Land the instances have 22 pairwise distinct block lengths, the regime in which both programs' fallbacks run (their gates are on the exhaustive state space $\prod_L(c_L+1)$ over distinct lengths, so $m=22$ alone does not reach them). On the tested repeated-length inputs at $m=22$, the exact branch ran and neither program disagreed with the reference, and on the distinct-length instances the reference solution takes 31.91--36.69\,s, above the limit.

Genetic Research is the exception for a different reason: its reference solution is incorrect on 41 of 300 random small instances against brute force (always too low) and cannot serve as an oracle there (Section~\ref{sec:verifiers}).

On the large two-sided Twin Echo instances the reference itself fails. Two runs used the same 24 random two-sided instances (8 at $N=10^4$, 10 at $5\cdot10^4$, 6 at $10^5$, drawn from one seed) and differ in the cap placed on the reference. In the first run, which tested the two capped programs, the cap is 120\,s: the reference exits without output on 5 instances, all at $N=10^5$, exceeds 120\,s on 1 (at $5\cdot10^4$), and solves the other 18. In the second run, which timed the two accepted Opus programs, the cap is 60\,s: the reference finishes 13 instances (all 8 at $10^4$ and 5 of the 10 at $5\cdot10^4$, in 31.7--52.8\,s at the larger size), exits without output on the same 5 instances at $10^5$, and reaches the cap on 6 (5 at $5\cdot10^4$ and 1 at $10^5$). At $N=10^5$ the reference therefore exits without output on 5 of 6 instances in both runs. In the first run both capped programs time out at 30\,s on every one of the 18 instances the reference solves, so at the stated limit on two-sided inputs neither the programs nor the reference meet the contract. The two accepted Opus programs that keep every history are slow at that scale too (in the second run each finishes at most 8 of the 24 instances within 120\,s), so neither the tested programs nor the reference was shown to meet the resource contract on the evaluated two-sided inputs at the stated maximum. The capped programs are incorrect, the exact programs are slow, and the hidden suite exposed neither problem.

In the random tests (Table~\ref{tab:random}), the observed discrepancies for the two Twin Echo programs, Swap Values, and Survey Line \code{6DNda5T} are on the worse side of the reference value, as a lost alternative predicts; above-reference values are also observed for Ember and Fuse \code{R6DG7sj} and \code{BJ5KRJ3}, and for Genetic Research \code{4qqE6mP}.

\begin{table}[H]
\centering\small
\begin{tabularx}{\textwidth}{@{}>{\raggedright\arraybackslash}p{1.75in}>{\raggedright\arraybackslash}Xrrr>{\raggedright\arraybackslash}p{1.3in}@{}}
\toprule
\textbf{Program} & \textbf{Instances (sizes)} & \textbf{Agree} & \textbf{Disagree} & \textbf{Timeout} & \textbf{Direction of disagreement}\\\midrule
Twin Echo \code{gb5QFNc} & 600 ($N\in[200,2{,}000]$) & 599 & 1 & 0 & worse\\
Twin Echo \code{gb5QFNc} & 18 ($N\in\{10^4,5\cdot10^4,10^5\}$; reference fails on 5 and exceeds 120\,s on 1 of 24) & 0 & 0 & 18 & ---\\
Twin Echo \code{8QPVLV2} & 600 ($N\in[200,2{,}000]$) & 599 & 1 & 0 & worse\\
Twin Echo \code{8QPVLV2} & 18 (same) & 0 & 0 & 18 & ---\\
Twin Archive \code{QbzoN8J} & 3{,}000 ($n\in[8,22]$) & 2{,}946 & 54 & 0 & worse\\
Survey Line \code{anngWGr} & 800 ($n\in[6,20]$) & 799 & 1 & 0 & worse\\
Survey Line \code{6DNda5T} & 800 ($n\in[6,20]$) & 705 & 95 & 0 & worse\\
Survey Line \code{ZuFaWR3} (protocol; 19 of 750 over five seeds of 150) & 150 ($n\in[6,20]$) & 144 & 6 & 0 & worse\\
Genetic Research \code{4qqE6mP} & 200 ($N\le600$, $T\in[13,16]$) & 197 & 3 & 0 & higher than the reference; not independently adjudicated\\
The Mysterious Land \code{PqUjJqN} & 30 (22 distinct lengths, $n\in[309,387]$) & 1 & 29 & 0 & worse\\
The Mysterious Land \code{cXtWhNz} & 30 (same) & 7 & 23 & 0 & worse\\
Swap Values \code{z2q3JRk} & 200 ($N\in[600,3{,}000]$) & 198 & 2 & 0 & worse\\
Ember and Fuse \code{R6DG7sj} & 200 ($(N,S)\in\{(18,9),(22,11),(25,12)\}$) & 163 & 37 & 0 & worse and better\\
Ember and Fuse \code{4RiBrgW} & 200 (same) & 163 & 37 & 0 & worse\\
Ember and Fuse \code{PTz8NHw} & 200 (same) & 160 & 40 & 0 & worse\\
Ember and Fuse \code{BJ5KRJ3} & 200 (same) & 172 & 28 & 0 & worse and better\\
Ember and Fuse \code{6gSzpfg} & 200 (same) & 106 & 94 & 0 & worse\\
\bottomrule
\end{tabularx}
\caption{The table reports reference discrepancies and timeouts under the task-specific random generators. Inputs were generated from fixed seeds within stated task limits, or, where limits were absent, near the programs' known restrictions. ``Disagree'' counts differences from the reference solution, not independently adjudicated failures; ``Timeout'' counts noncompletion. ``Direction of disagreement'' is reported only where justified: ``worse'' means lower than the reference for a maximization task and higher for a minimization task; ``better'' means the reverse, and the direction is relative to the reference unless stated. Direction summaries use at most the first twenty recorded disagreements per program; aggregate disagreement counts include all detected discrepancies. For comparison, the seeded domain of the adjudication (Section~\ref{sec:protocol}) used $N\in[2,8]$ for Twin Echo, $n\in[3,6]$ plus three probes at $n\in[16,20]$ for Twin Archive, and $n\in[2,4]$ for Survey Line, and found none of the five incorrect programs on the diagnostic tasks that were known before the protocol ran.}
\label{tab:random}
\end{table}

\item \textbf{Disagreements settled without the reference}\par
The three shared-game references use a source-trace model whose exactness has not been established, so a disagreement with one of them outside the small-domain oracle checks ($n\ge8$ here) is, by itself, evidence only as strong as the reference. The plan constructor of Section~\ref{sec:proving} removes that dependence. On the 54 Twin Archive instances where \code{QbzoN8J} disagrees with the reference, the constructor meets the reference on 54 and the forward simulator confirms every plan; none is left open. On Survey Line it meets the reference on the one \code{anngWGr} disagreement and on 95 of the 95 \code{6DNda5T} disagreements, and on the 12-round witness it exhibits a permitted plan of score 12,001,014 against \code{6DNda5T}'s 11,003,014. No plan beat a reference. On 60 further random instances per task at the stated limits, with no program involved, the constructor meets the reference on 55 (Twin Archive), 58 (Survey Line), and 58 (Paired Belt). On those instances the constructor reproduces the reference value; this does not prove the relaxation tight in general. On the remaining instances the constructor fell short of the reference, and the data do not show whether the beam or the relaxation is responsible; no confirmed disagreement rests on these instances.

\item \textbf{Hidden-suite results after targeted edits}\par
We distinguish four measurements for an edited program: witness-value restoration, hidden-suite completion, hidden-test runtime, and runtime on additional random inputs. The eight edited archive programs pass their suites 15 of 15, but for seven of them the changed computation is not exercised by the hidden suite, so these passes do not test the modified behavior. The original restriction executes on the hidden suite for four programs with tested edits (the two Twin Echo programs, Swap Values, and Survey Line \code{6DNda5T}; Table~\ref{tab:coverage} and Section~\ref{sec:why}). Swap Values' edit passes 15 of 15, and \code{6DNda5T} with its beam raised to 20,000 passes 15 of 15; both finish within half the 30\,s limit on the hidden suite. Neither edited program was timed on additional random instances, because random testing of these tasks used only the original programs, so their runtime on general inputs is not measured. The Mysterious Land edit does not change any hidden-test output (its branch does not run there) and is the only edited program with random timings: 13.54\,s on five random instances with 22 distinct lengths, within half the limit; on five instances with 23 distinct lengths it runs its own fallback but disagrees with the reference solution on all five, so a timing margin alone does not establish correctness. The edit is witness-specific by construction: it admits exactly the $2^{22}$ regime and nothing larger; the original agrees with the reference solution on none of the ten instances. The two cap-lifted Twin Echo programs pass 13 of 15 hidden tests and time out at 30\,s on hidden tests 14 and 15, the two largest in the draft suite of the task, whose expected outputs match those used by the verifier. Those two exceed the stated limit ($N=100{,}002$ and $N=200{,}000$ against $N\le10^5$), so these timeouts do not show a resource violation within the published contract. Passing the hidden suite shows completion only on the tested inputs, not feasibility at the maximum the contract allows.

\begin{table}[!htbp]
\centering\small
\setlength{\tabcolsep}{4pt}
\begin{tabularx}{\textwidth}{@{}>{\raggedright\arraybackslash}p{1.55in}>{\raggedright\arraybackslash}p{1.45in}>{\raggedright\arraybackslash}X>{\raggedright\arraybackslash}p{0.95in}>{\raggedright\arraybackslash}p{1.15in}@{}}
\toprule
\textbf{Program} & \textbf{Restriction (trigger)} & \textbf{Hidden suite reaches} & \textbf{Original: pass, slowest} & \textbf{Edited: pass, slowest}\\\midrule
Twin Echo \code{gb5QFNc} & keeps 200 histories & cap binds on hidden inputs & 15/15, 2.62\,s & 13/15; timeout on two hidden tests (hidden tests 14 and 15)\\
Twin Echo \code{8QPVLV2} & keeps 120 histories & same & 15/15, 3.84\,s & 13/15; timeout on two hidden tests (hidden tests 14 and 15)\\
Genetic Research \code{4qqE6mP} & frontier cap 4,096 masks & frontier never exceeds 5 masks & 15/15, 0.02\,s & 15/15, 0.02\,s\\
School Manager \code{thWePv5} (supplementary) & exact search for $\le16$ stops & at most 10 stops per bus; the reference solution supports $\le10$ & 15/15, 0.60\,s & 15/15, 0.70\,s\\
The Mysterious Land \code{PqUjJqN} & exact DP below 4,000,000 states & at most $2^{14}=16{,}384$ candidate states & 15/15, 3.70\,s & 15/15, 3.71\,s\\
The Mysterious Land \code{cXtWhNz} & fallback above 3,000,000 candidate states; width cap 20,000 & fallback gate never reached & 15/15, 4.30\,s & no intervention\\
Swap Values On Tree \code{z2q3JRk} & start vertices limited by a 300,000 work budget & $N=1{,}000$ on 12 hidden tests: seven search 300 start vertices; five return early & 15/15, 1.33\,s & 15/15, 4.55\,s (all start vertices)\\
Ember and Fuse \code{R6DG7sj} & exhaustive below 300,000 subsets & $\binom{N}{S}\le120$; the $N=25$ case has $S=25$ & 15/15, 0.02\,s & 15/15, 0.02\,s\\
Ember and Fuse \code{4RiBrgW}, \code{PTz8NHw}, \code{BJ5KRJ3}, \code{6gSzpfg} & heuristic above 400,000 / 300,000 / 3,000,000 / 200,000 subsets & same & 15/15 each, 0.02\,s & 15/15 each, $\le0.02$\,s\\\midrule
Twin Echo Opus \code{Q8cATdf}, \code{y3XGSfn} (accepted) & none & --- & 15/15, 2.33\,s and 10.12\,s & \\
Twin Archive \code{QbzoN8J}; Survey Line \code{anngWGr} (accepted, incorrect on witness) & collision; omitted history & $n\le20$ (limits 22 and 20) & 15/15 each, 0.36\,s, 0.10\,s & no intervention\\
Survey Line \code{6DNda5T} & beam of 6,000 states (truncation executes on the suite) & $n\le20$ & 15/15, 4.06\,s & 15/15, 13.59\,s (beam 20,000)\\
Reference solutions, eight tasks (C++) & --- & all cases & all cases, slowest 1.19\,s & \\
\bottomrule
\end{tabularx}
\caption{Replaying the original and edited programs distinguishes a witness repair from a program that meets the full hidden-suite resource limits. Program rows report original results and, where an edit was tested, targeted-edit results on 15 hidden tests. The reference summary includes 101 hidden tests for Paired Belt and 15 per other diagnostic task. Checks require exact output-token agreement within 30\,s per case under replay (Appendix~\ref{app:time}). ``Hidden suite reaches'' reports the restriction-related size actually exercised; timings are specific to the replay environment.}
\label{tab:hidden}
\end{table}

\item \textbf{The Twin Archive collision, instrumented}\par
\code{QbzoN8J} represents each bank by (penalty resting in slot $t-1$, a frontier, the penalty of a block pushed one slot ahead); these fields do not record changes to slots beyond the one directly ahead. On the six-slot witness the exact oracle's optimal plan acts on slots 5 and 6, far ahead of the scoring frontier, in round 1 and leaves a block parked there until round 5; after round 1, the program's fields do not distinguish that parked configuration from the idle one. The history that made that move and the history that did nothing then have identical program fields, $((2,1,\varnothing),(5,1,\varnothing))$, and residual optima 9 and 11. Thus the histories violate Eq.~\eqref{eq:sufficient}. The program's answer, 17, is the best over the histories it can represent; the exact optimum is 16.

\item \textbf{The Survey Line omitted history, instrumented}\par
\code{anngWGr} represents a history by (index of the blueprint gap most recently observed on line 1, the same on line 2, scheduling slack) under the assumption, stated in its own comments, that every inspected position observes a blueprint gap, that observed indices are nondecreasing along a line, and that each gap is observed on one contiguous block of positions; the reference's source-trace state differs from it in one transition, ``credit zero'', which the program omits. On the 4-round witness (blueprint positions $(1,1,1,1)$ and $(2,2,3,5)$, gaps $(1,0,0,0)$ and $(2,0,1,2)$) the reversed game has one optimal plan, with value 10: in the first reverse step line 1 moves its only nonzero gap one slot ahead and erases the vacated slot, so the first inspection sees an erased, zero-length interval and the gap of length 1 is inspected at the three later positions. A history that observes an erased interval has no state in the program's representation. The history that pays the same at the first inspection by observing a zero-valued blueprint gap instead (moving gap 2 onto slot 1) does have one, (2, 1, 0), and its residual optimum is 6 against 8 for the erasing history, so the game distinguishes the two (Section~\ref{sec:collision}). Over all 28,561 move sequences on the witness, the best total among histories the program can name is 9, its output.

\item \textbf{The shared game and the plan constructor}\par
Write the state of one row as its sequence of values. Paired Belt's turn is: optionally, in at most one of the two rows, swap an adjacent pair and set exactly one of the two swapped entries to 0, then score column $t$. Twin Archive's round is the same, with at most one such migration across both banks, the erased value $D$, and the sum minimized; since every penalty lies in $[0,D]$, $c\mapsto D-c$ maps one to the other and the optimal values satisfy $\mathrm{penalty}=2nD-\mathrm{score}$. Survey Line, in interval lengths $g_j=x_j-x_{j-1}$, has forward operations A at $j$ (requires $g_j=0$; sets $(g_j,g_{j+1})\leftarrow(g_{j+1},d)$) and B at $j$ (requires $g_{j+1}=0$; sets $(g_j,g_{j+1})\leftarrow(d,g_j)$) with $d\in[0,10^6]$ free, inspections of interval $n-t+1$ before the operation of round $t$, a free start, and the blueprint as the required end.

Run backwards from the blueprint, A becomes $(a,d)\to(0,a)$ and B becomes $(d,a)\to(a,0)$: a swap followed by erasure of exactly one entry, leaving the other value intact, followed by the inspection of slot $t$, which is Paired Belt's turn, and the reversed game's final state is the forward game's start, which the statement leaves free. Since the forward game never destroys a nonzero length, every value ever present is a blueprint length or 0, so the bound $d\le10^6$ never binds.

The plan constructor is a beam search over exact configurations of the two rows (width 40,000; the few instances left open at that width were settled with widths of 400,000 to 3,000,000), ranked by cost so far plus the cost of doing nothing, with configurations equal on the still-uninspected slots merged; it emits the move sequence of its best plan. A separate checker replays that sequence in a simulator written from each statement, for Survey Line after converting the reverse plan into a start arrangement and a forward operation sequence and checking permissibility, the position bounds, and the final blueprint. Its value equals the constructor's on every plan reported in this paper.

\item \textbf{Random testing at the input limits (details)}\par
The Twin Echo, Twin Archive, and Survey Line instances span several regimes (side mix, attribute ranges, constraint tightness for Twin Echo; $n\le22$ with varied penalty distributions for Twin Archive; $n\le20$ with varied step sizes for Survey Line). The Twin Archive reference and \code{QbzoN8J} agree with the exhaustive oracle on the 60 seeded instances at $n\le6$. Their 54 disagreements occur at $n\in\{8,12,16,20,22\}$ (eight below $n=16$), outside that oracle check; the plan constructor proves \code{QbzoN8J} incorrect on all 54 without appeal to the reference.

\item \textbf{References at scale}\par
All eight reference solutions pass every hidden test, the slowest in 1.19\,s, at $N$ up to 200,000 (Deferred Clearance), 100,000 (Twin Maturity), and 50,000 (Octant, Resonant Core), and on all 15 Twin Echo hidden tests; the three source-trace tasks have hidden tests up to $n=20$ for Twin Archive (stated maximum 22), $n=20$ for Survey Line (its maximum), and $n=22$ for Paired Belt (its maximum). Timings are from one run per case under replay.
\end{enumerate}

\section{Uniform retrospective protocol: full results}\label{app:protocol}
The main text reports two outcomes, ``not falsified'' and ``met tested resource limits'' (Table~\ref{tab:protocol}); Table~\ref{tab:protocol-full} also reports the protocol's combined result, \emph{All checks, no flag}: both scores and no coverage flag. The protocol of Section~\ref{sec:protocol} was applied to every recoverable program of the eight diagnostic tasks (92 programs: the initial grid and the Fable reruns), with a budget of up to $R=150$ random instances per program within the stated limits (Twin Echo at $N\in[200,2{,}000]$; Twin Archive $n\le22$, Survey Line $n\le20$, Paired Belt $n\le22$, Twin Maturity $N\le10^5$, Deferred Clearance $N\le2\cdot10^5$, Resonant Core $N\le5\cdot10^4$, Octant $N\le10^5$). We used a 30\,s limit per random instance and per hidden test, took the seeded-domain and witness results from the earlier adjudication stage, and computed the heuristic coverage flag over the hidden suite. For each program, random testing stops when either the timeout count or the execution-error count reaches three. Of the 52 accepted programs, 47 attempted all 150 inputs; the other five stopped early under this rule and had no disagreement on the inputs they completed. On the shared game the protocol applied the plan constructor (width 20,000) to a program's random-test disagreements only until three had been proved nonoptimal, so this stage verified at most three discrepancies per program, and no plan beat a reference; the 156 disagreements on which confirmed cases rest were settled by separate constructor verifications (Appendix~\ref{app:hidden}).

Random testing exposed four of the five previously known incorrect accepted programs. The fixed witnesses caught the fifth. With \code{ZuFaWR3}, which random testing discovered, random tests detected five of the six in this run (Table~\ref{tab:protocol-wrong}).

Of the 46 accepted programs with no observed output discrepancy, twelve did not meet the combined criterion: six exceeded the time limit and six others were excluded only by the heuristic coverage flag. Appendix~\ref{app:audit} reports changes in verifier outcomes under replay.

\begin{table}[!htbp]
\centering\footnotesize
\setlength{\tabcolsep}{2pt}
\begin{tabular*}{\textwidth}{@{}l@{\extracolsep{\fill}}rrrrrrrr@{}}
\toprule
\textbf{Task} & \textbf{Programs} & \textbf{Accepted} & \textbf{Suite} & \textbf{Seeded} & \textbf{Random: completed and agreed (disagree / timeout)} & \textbf{Witness} & \textbf{Flag} & \textbf{All checks, no flag}\\\midrule
Twin Echo Relay & 12 & 4 & 5 & 12 & 11 (1 / 0) & 10 & 1 & 3\\
Twin Archive Audit & 10 & 6 & 6 & 7 & 5 (3 / 3) & 6 & 0 & 5\\
Survey Line Reconstruction & 12 & 7 & 7 & 10 & 4 (6 / 2) & 7 & 0 & 4\\
Paired Belt Scoring & 12 & 3 & 3 & 11 & 3 (7 / 2) & 5 & 0 & 3\\
Twin Maturity & 12 & 8 & 8 & 11 & 12 (0 / 0) & 12 & 4 & 5\\
Deferred Clearance & 12 & 11 & 12 & 12 & 12 (0 / 0) & 12 & 1 & 11\\
Resonant Core & 12 & 8 & 8 & 12 & 6 (0 / 6) & 12 & 1 & 5\\
Octant Clockwork & 10 & 5 & 6 & 10 & 1 (1 / 9) & 10 & 1 & 0\\
\bottomrule
\end{tabular*}
\caption{Per-task results of the uniform protocol on the 92 recoverable programs on the eight diagnostic tasks, separating observed answer agreement from resource completion at each checking stage. Counts include all programs on the eight diagnostic tasks, not just originally accepted ones. ``Suite'' means every hidden test passed within 30\,s; ``Seeded'' and ``Witness'' count programs agreeing with the reference on those inputs (an empty fixed-witness set contributes no evidence); ``Random'' gives the number with full agreement across $R$ inputs and, in parentheses, those with at least one disagreement or timeout (categories can overlap). Programs stopped early are excluded from this full-agreement count. ``Flag'' is the heuristic coverage flag; among accepted programs it fires on 3 Twin Maturity programs and 1 each on Deferred Clearance, Resonant Core, and Octant Clockwork (6 of 52 in all, none independently shown incorrect by the evaluated checks). Twin Echo's flag also saw the first 40 random instances and Deferred Clearance's, Resonant Core's, and Octant's the first 10, which can only remove flags, never add them. ``All checks, no flag'' counts programs meeting the protocol's agreement, resource, and coverage conditions; for Twin Echo these use reduced input sizes. These counts establish neither correctness nor feasibility at an untested maximum.}
\label{tab:protocol-full}
\end{table}

\begin{table}[H]
\centering\small
\setlength{\tabcolsep}{4pt}
\begin{tabularx}{\textwidth}{@{}>{\raggedright\arraybackslash}p{1.5in}l>{\raggedright\arraybackslash}p{1.85in}l>{\raggedright\arraybackslash}X@{}}
\toprule
\textbf{Incorrect accepted program} & \textbf{Seeded agreement} & \textbf{Random discrepancies (constructor-verified subset)} & \textbf{Witness agreement} & \textbf{Caught without fixed witnesses by}\\\midrule
Twin Echo \code{8QPVLV2} & 40/40 & 1 of 150 & 0/2 & random (1/150)\\
Twin Echo \code{gb5QFNc} & 40/40 & 0 of 150 & 0/2 & nothing: witness only\\
Twin Archive \code{QbzoN8J} & 60/60 & 5 of 150 (3 proved) & 2/3 & random (5/150)\\
Survey Line \code{6DNda5T} & 60/60 & 26 of 150 (3 proved) & 3/4 & random (26/150)\\
Survey Line \code{anngWGr} & 60/60 & 1 of 150 (1 proved) & 3/4 & random (1/150)\\
Survey Line \code{ZuFaWR3} (found by the protocol) & 60/60 & 6 of 150 (3 proved) & 4/4 & random (6/150)\\
\bottomrule
\end{tabularx}
\caption{Which checks catch each of the six incorrect accepted programs on the diagnostic tasks: different checks catch different programs, and the program-derived witness is not always the decisive one. ``Seeded'' and ``Witness'' give the fraction of those inputs on which the program agrees with the reference (0/2: it disagrees on both witnesses). ``Random'' counts discrepancies among 150 inputs at the stated limit (for Twin Echo, below it). The witnesses that catch \code{gb5QFNc}, \code{8QPVLV2}, \code{anngWGr}, and \code{6DNda5T} were developed from the program or another program on its task. The witness that catches \code{QbzoN8J} has no recorded origin; no fixed witness catches \code{ZuFaWR3}, which was discovered by program-independent random testing at the stated limit. For shared-game disagreements, the protocol stops constructor follow-up for a program once three discrepancies have been verified; parenthesized counts are the subset adjudicated there, not the number that could be proved.}
\label{tab:protocol-wrong}
\end{table}

\section{Verifier audit: references, suites, statements, and replay-dependent verdicts}\label{app:audit}
Section~\ref{sec:verifiers} summarizes our audit of the references, suites, and statements for these thirteen tasks; Table~\ref{tab:audit} gives the result for each task.

Five observations qualify the audit:
\begin{enumerate}[label=\arabic*.]
\item \code{4qqE6mP} has a timing-dependent restriction: it shrinks its cap (to 256 after 4\,s and to 64 after 10\,s of wall clock), so its output on large inputs can depend on hardware speed.
\item The Mysterious Land's reference, exponential in the number of distinct block lengths, would fail the reference-quality gate (Section~\ref{sec:tasks}) in the regime where its programs' fallbacks run, but its task states no limit and carries no gate.
\item The Swap Values statement defines vertex values but describes the path sum as a sum of edges; we use the vertex-value reading, which is consistent with the swap operation and the supplied samples. On the diagnostic tasks one Sol run took a constraint literally (every value at least 1) where the samples use 0 and returned 0 on all 15 hidden tests; one Gemini run parsed the stated input format where the tests use another.
\item We replayed 92 programs on the diagnostic tasks under the original 30\,s limit. One Paired Belt program has no original grade, so a verdict change is defined for 91. Seven of those 91 verdicts changed: five rejected programs pass (Twin Echo Sol \code{5o8vFuY}; Deferred Clearance Fable \code{R36PGPw}; Octant Opus \code{S6iYfcH}, \code{TEz7TXm}, and Fable \code{CfbgvMW}) and two accepted Octant programs time out on one hidden test. These changes show that verdicts are sensitive to the replay environment and timing; the experiment does not show that hardware speed alone caused them.
\item The Twin Archive statement bounds every penalty by $D$ in its text, with $D\le10^6$, while its constraints allow penalties up to $10^9$. All Twin Archive witnesses used here satisfy the bound.
\end{enumerate}

\begin{table}[H]
\centering\footnotesize
\setlength{\tabcolsep}{3pt}
\begin{tabularx}{\textwidth}{@{}>{\raggedright\arraybackslash}p{1.05in}>{\raggedright\arraybackslash}X>{\raggedright\arraybackslash}p{1.6in}>{\raggedright\arraybackslash}p{1.3in}>{\raggedright\arraybackslash}p{1.1in}@{}}
\toprule
\textbf{Task} & \textbf{Reference} & \textbf{Statement} & \textbf{Suite reach} & \textbf{Replay verdict flips}\\\midrule
Twin Echo Relay & exact; \textbf{no output at the stated $N=10^5$} on two-sided inputs (5 of 6, in both runs); at $5\cdot10^4$ it exceeds the 120\,s cap on 1 of 10 and, in the 60\,s run, finishes only 5 of 10 (31.7--52.8\,s) & constraints listed twice & suite acceptance does not establish general two-sided resource feasibility & 1 of 12\\
Twin Archive Audit & relaxation; constructor matches 55/60 at $n=22$; global tightness unproved & constraints listed twice; text bounds every penalty by $D$, constraints allow $10^9$ & $n\le20$ of 22 & 0 of 10\\
Survey Line Reconstruction & relaxation; constructor matches 58/60; global tightness unproved & constraints listed twice & $n\le20$ (full) & 0 of 12\\
Paired Belt Scoring & relaxation; constructor matches 58/60; global tightness unproved & constraints listed twice & 101 cases, $n\le22$ (full) & 0 of 11 graded\\
Twin Maturity & \textbf{fails on 129 of 279} random inputs within the stated constraints (abort or allocation) & \textbf{value bound ``$\ge1$'' contradicts the $-1$ fields of its own format and the 0 in its samples}; constraints twice & $N\le10^5$ (full) & 0 of 12\\
Deferred Clearance & exact; brute force 2,000/2,000 & \textbf{value bound ``$\ge0$'' contradicts the $-1$ field of its format}; constraints twice & $N\le2\cdot10^5$ (full) & 1 of 12\\
Resonant Core & exact; brute force 2,000/2,000 & constraints twice & $N\le5\cdot10^4$ (full) & 0 of 12\\
Octant Clockwork & exact; oracle 40/40 & Statement shown to the agent not checked against the original & $N\le5\cdot10^4$ of $10^5$ & \textbf{5 of 10}\\
Genetic Research & \textbf{incorrect on 41 of 300} small instances against brute force; all 15 suite outputs are correct & no limits stated & $\le12$ traits: the accepted program's $2^{12}$ cap cannot bind & 0 of 1\\
School Manager (supplementary) & compiled-in bound of 10 stops; returns 357 for a true 415 at 17 stops & no limits stated & at most 10 stops per bus against the accepted program's cutoff of 16 & 0 of 1\\
The Mysterious Land & exact but exponential: 31.91--36.69\,s on random instances at 22 distinct lengths (72.49\,s on the witness; above the limit), 73.02--125.09\,s at 23 & no limits stated & $2^{14}$ candidate states against a threshold of $4{,}000{,}000$ & 0 of 2\\
Swap Values On Tree & exact, 1.36\,s on the witness & one phrase ambiguous (declared reading used) & $N=1{,}000$; the budget's restriction runs & 0 of 1\\
Ember and Fuse & exact, 0.82\,s on the witness & modulo of a negative value is language-dependent & $\binom{N}{S}\le120$ against thresholds of 200,000+ & 0 of 5\\
\bottomrule
\end{tabularx}
\caption{Audit of the references, statements, and hidden suites of the thirteen audited tasks. A verifier verdict can depend on reference defects, ambiguous contracts, suite reach, or the replay environment. ``Replay verdict flips'' counts original pass/fail decisions that change on replay (Appendix~\ref{app:time}) with the same 30\,s limit; one Paired Belt program was replayed but has no original grade, so its verdict cannot change. The columns describe distinct, potentially overlapping limitations. An unproved relaxation leaves the reference's tightness unresolved; it is not a demonstrated reference error.}
\label{tab:audit}
\end{table}

\section{LLM-judge consistency scores and auxiliary label checks}\label{app:judges}
Table~\ref{tab:judges} gives the judge scores behind Section~\ref{sec:judges}.

\begin{table}[!htbp]
\centering\small
\begin{tabularx}{\textwidth}{@{}>{\raggedright\arraybackslash}Xrrrr@{}}
\toprule
\textbf{Program} & \textbf{State matches plan} & \textbf{Transitions match} & \textbf{State defined} & \textbf{Complexity matches}\\\midrule
Genetic Research \code{4qqE6mP} & 0.67 & 1.00 & 1.00 & 0.67\\
School Manager (supplementary) \code{thWePv5} & 1.00 & 1.00 & 1.00 & 1.00\\
The Mysterious Land \code{PqUjJqN} & 1.00 & 1.00 & 1.00 & 1.00\\
Swap Values \code{z2q3JRk} & 1.00 & 1.00 & 1.00 & 0.67\\
Ember and Fuse \code{R6DG7sj} & 1.00 & 1.00 & 0.67 & 0.67\\
Ember and Fuse \code{4RiBrgW} & 1.00 & 1.00 & 0.33 & 1.00\\
Ember and Fuse \code{PTz8NHw} & 1.00 & 1.00 & 1.00 & 1.00\\
Ember and Fuse \code{BJ5KRJ3} & 1.00 & 1.00 & 1.00 & 1.00\\
Ember and Fuse \code{6gSzpfg} & 1.00 & 1.00 & 0.33 & 0.67\\
The Mysterious Land \code{cXtWhNz} & 1.00 & 1.00 & 1.00 & 1.00\\\midrule
Ten graded programs (mean) & 0.97 & 1.00 & 0.83 & 0.87\\
365 accepted programs outside the restriction flags (mean) & 0.99 & 0.99 & 0.96 & 0.74\\
\bottomrule
\end{tabularx}
\caption{The LLM judges usually rated the accepted programs as consistent with their own plans, even when the outputs were incorrect. Each program entry is the mean of three binary judgments on an LLM-scored rubric item; the last two rows average these scores across programs. Rows report the ten graded archive programs (the nine confirmed programs and School Manager, which is supplementary) and the 365 accepted archive programs outside the 13 restriction-flagged programs; the three flagged but not falsified programs are omitted. Columns: implemented state matches the stated implementation plan; transitions match the derivation; state meaning is defined; stated complexity matches the code. None directly asks whether the representation preserves every future-relevant distinction: that separate sufficiency question was not LLM-scored.}
\label{tab:judges}
\end{table}

The judges were GLM-5.2 (Z.ai), Kimi K3 (Moonshot AI), and GPT-5.6 Luna (OpenAI). Each read the full trajectory; they are automated graders, not independent human annotators.

Two further checks bear on these scores.
\begin{enumerate}[label=\arabic*.]
\item A stricter rule that flags a program when \emph{any} judge says no does not recover the rest: on state match it flags 1 of the 10 graded programs and 9 of the 365 accepted programs outside the restriction flags; on ``state meaning defined or recoverable'' it flags 3 of the 10 and 41 of those 365.
\item Separately, a blinded second-pass AI adjudication over 11 candidate complete-failure cells plus 12 controls agrees with the first pass on 20/23 and confirms 8/11 candidate cells with identical mechanism labels; three cases remain unclear. A separate human check of the same 23 cases (11 candidates, 12 controls) agreed with the final assignments on 23 of 23; the record gives no reviewer count, credentials, or blinding, so it is reported as a retrospective check, not a calibrated annotation study.
\end{enumerate}

\section{Provenance and independence of the correctness evidence}\label{app:oracles}
\begin{table}[!htbp]
\centering\small
\setlength{\tabcolsep}{4pt}
\begin{tabularx}{\textwidth}{@{}>{\raggedright\arraybackslash}p{2.55in}>{\raggedright\arraybackslash}p{1.2in}>{\raggedright\arraybackslash}X@{}}
\toprule
\textbf{Evidence component} & \textbf{Origin and timing} & \textbf{How it was checked}\\\midrule
Reference solutions, eight tasks (not included in the package) & before the model runs & bundled hidden tests 15/15 (101/101 Paired Belt); exhaustive oracle on 40--60 seeded instances for six tasks, and brute force oracles written from the statements during the audit for Deferred Clearance and Resonant Core (2,000 of 2,000 instances each); hidden-suite scope and replay results in Appendix~\ref{app:hidden}\\
Hidden suites, all tasks (held-out tests) & before the model runs & replay reproduces 50 of the 52 original acceptances of programs on the diagnostic tasks; two Octant programs time out under the 30\,s limit (Appendix~\ref{app:audit})\\
C++ solution of Ember and Fuse used for the tie rule (not included in the package) & supplied as the task's reference solution; not verified to be the same program as the reference solution in the task package & agrees with the exhaustive oracle on the witness and eight $N=22$ instances\\
Grading rubric for agent reasoning, dated 17 August 2026 & before the eight diagnostic tasks were created & includes the binary item ``does the state retain all future-relevant information?''; the LLM judges did not score it\\
Twin Echo permitted-subsequence oracle & during the audit, after inspecting \code{gb5QFNc} & agrees with the constructive proof on the family; with the reference on 40 seeded instances\\
Archive-task oracles: Held--Karp (School), subset DP (Mysterious Land), root enumeration (Swap Values), subset enumeration (Ember) & during the audit, after inspecting the programs & exhaustive by construction on the witness domain; three of the four witness values (Mysterious Land, Swap Values, Ember) reproduced by the tasks' reference solutions, and School Manager's reference solution does not support its witness size (Appendix~\ref{app:hidden})\\
Reference solutions, five archive tasks (not included in the package) & before the model runs & hidden suites 15/15 each; return the exact witness values for Swap, Ember, and Mysterious Land and agree with the audit oracles on 100--200 small instances each; Genetic Research's is incorrect on 41 of 300 small instances against brute force; School Manager's supports at most 10 stops\\
Cap-activation oracle and generated instances & during the audit & each falsified program's own exact branch returns the oracle value once lifted (14 of 14 pairs)\\
Twin Archive exhaustive oracle & during the audit & agrees with the reference on 60 seeded instances ($n\le6$)\\
Twin Archive and Paired Belt weakened oracles & during the audit, after inspecting \code{QbzoN8J} and the Fable programs & weakened oracle (a model of the hypothesized omission); reproduces the programs' incorrect values; not an intervention\\
Survey Line exhaustive oracle & during the audit & agrees with the reference on 60 seeded instances; a separate sweep covered 7,290 instances\\
Brute force oracles, Deferred Clearance and Resonant Core & during the audit, from the statements & agree with the references on 2,000/2,000 and 2,000/2,000 random small instances\\
Plan constructor and forward simulators for the shared game & during the audit, from the statements & simulators written from each statement verify permissibility and reproduce the constructor's value for every plan supporting a confirmed disagreement\\
Uniform follow-up protocol (Section~\ref{sec:protocol}) & during the audit & applied to every recoverable program; the hidden-suite stage needs the hidden suites\\
Distances and Max Or Min oracles & during the audit & exhaustive enumeration on seeded trees; Max Or Min conditional on the shipped evaluator\\
\bottomrule
\end{tabularx}
\caption{The correctness evidence uses distinct components for discovery, correctness adjudication, and causal replay. For each component, the table states whether it preceded or followed the agent runs, and how it was checked.}
\label{tab:oracles}
\end{table}

Table~\ref{tab:oracles} distinguishes task materials written before the runs from diagnostic artifacts created during the audit. The exhaustive oracles enumerate solutions on their stated finite domains and are cross-checked against the task's reference solution where that solution is itself reliable: the Genetic Research, Swap Values, Ember and Fuse, and Mysterious Land reference solutions reproduce the oracle values on their witnesses (for Genetic Research, on the witness only; Section~\ref{sec:verifiers}), and the Twin Archive and Survey Line oracles agree with the references on 60 seeded instances. A weakened oracle, such as the one that reproduces \code{QbzoN8J}'s 17, models the hypothesized omission and is not an intervention on the program.

Witness outputs and interventions were rechecked by rerunning the programs on the witnesses (Appendix~\ref{app:ledger}); their correctness additionally depends on the independent derivations and checks described above. We used generative AI to write audit code and reconstruct submitted programs; separate proofs, exhaustive checks, and plan simulations provide the correctness evidence described in this appendix, and shared implementation errors remain possible.

\FloatBarrier
\section{Outcomes by model route}\label{app:routes}

The four routes are labeled Opus, Gemini, Sol, and Fable, recorded under the configuration identifiers claude-opus-5, gemini-3.1-pro-preview, gpt-5.6-sol (high reasoning effort), and claude-fable-5, respectively; the Sol route is a GPT-5.6 configuration (Use of AI assistance). Route labels do not authenticate a serving checkpoint.

Each recoverable program received the same seeded tests for its task.

\begin{enumerate}[label=\arabic*.]
\item \textbf{The eight diagnostic tasks}\par
The reporting grid has three runs per route and task (24 per route, 96 in all). The original verifier accepted 53 of the 96; the grid counts 13 accepted Fable programs on its 24 Fable runs. Two of the 53, accepted Octant programs from Sol and Gemini, could not be reconstructed; the other 51 all agree with the reference solution on the seeded domain, so on this program-independent check, the agreement counts equal the recoverable acceptance counts. Four of the five catching witnesses were built from a program of the same route as the program they catch, and the fifth has no recorded origin (Table~\ref{tab:protocol-wrong}), so these counts do not support a route comparison on state validity. The protocol population (Table~\ref{tab:protocol}) also includes the one Fable Survey Line run from the initial grid that was accepted and recovered, \code{ZWmdLce} (60/60 seeded, 4/4 witnesses), so it counts 14 (9 from the initial grid and 5 from the later reruns, 24 programs in all). The four routes' 53 grid passes plus \code{ZWmdLce}, less the two unrecoverable programs, give the 52 accepted programs of Section~\ref{sec:rate} (Appendix~\ref{app:denominators}).
\item \textbf{The archive tasks}\par
On the 67 archive tasks, the only diagnosis applied uniformly is our classification of the 86 route--task cells in which a route failed all three runs while another route passed; each cell received one primary explanation. State mechanisms account for 8, contract readings for 25, computational closure for 13, other semantic errors for 20, and 20 are unresolved or had no solution. The lexical restriction screen led to witness testing of 13 accepted archive programs, ten of them Opus; ten of the 13 were falsified. Separately, six of Sol's 78 accepted archive programs received witness or other targeted checks, although none was flagged by the lexical screen.
\end{enumerate}

\section{Proposed benchmark design and what a diagnosis should report}\label{app:design}
This appendix proposes a prospective benchmark and evaluation procedure based on the existing diagnostic tasks. The proposed benchmark and prospective experiments have not been implemented or run. The procedure has four steps.
\begin{enumerate}[label=\arabic*.]
\item \textbf{Choose the tasks}\par
The seven tasks that produced confirmed failures provide candidate material, after validating their contracts, references, and suites and repairing them where needed. Once the responsible state decision has been identified, a case can serve as a template for a specific state failure. Four of the diagnostic tasks' six games yielded no independently falsified accepted program under these checks (Table~\ref{tab:tasks}); additional tasks could test whether mode state, accumulated summaries, and justified compression produce accepted failures.
\item \textbf{Specify each task before generating programs}\par
Document what a correct solution must retain, which information it may safely discard, and a plausible shortcut that would fail. For representation or retention defects, specify histories affected by that shortcut and a continuation that makes the lost distinction change the answer. For transition defects, specify the invariant an update must preserve. Finally, justify the proposed exact algorithm's resource requirements within the stated limits. Develop witness families from these specifications, and separate development and test cases by construction template rather than random seed. Review the task specifications before running models so that task inclusion does not depend on the generated outcomes.
\item \textbf{Run the programs}\par
The prompt should state size, time, and language limits. Include control implementations with known-correct behavior on the evaluated domains, and report the task and program denominators separately. If comparing task types, define and match the control tasks before generation. The random-testing budget $R$ should be fixed in advance and sized by pilot runs against known defect families; the retrospective detection frequencies of Section~\ref{sec:rate} show how widely catch rates can differ, not what budget to use.
\item \textbf{Report each diagnosis}\par
A diagnosis should state the task contract, the program's intended state obligation (from the state specification), the witness with its independent correctness check, the mechanism and any intervention performed, and the reliability and coverage of the checks; acceptance, semantic status, mechanism specificity, and intervention should not be collapsed into one score.
\end{enumerate}
\end{document}